\documentclass[10pt,twocolumn,letterpaper]{article}

\usepackage[pagenumbers]{cvpr}

\usepackage{float}
\usepackage{multirow}
\usepackage{booktabs}
\usepackage{multirow}
\usepackage{makecell}
\usepackage{float} % 使用 [H] 时需要

\usepackage{algorithm}
\usepackage{algpseudocode}
\algrenewcommand\algorithmiccomment[1]{\hfill$\triangleright$~{\footnotesize #1}}

\definecolor{cvprblue}{rgb}{0.21,0.49,0.74}
\usepackage[pagebackref,breaklinks,colorlinks,allcolors=cvprblue]{hyperref}

\def\confName{CVPR}
\def\confYear{2027}

\title{SpikeFlowVLA: Vision-Language-Action Modeling with Logic-Gated Spiking Flow Matching}

\author{Guoying Sun\textsuperscript{1}\quad Weiyu Guo\textsuperscript{2}\quad Tong Shao\textsuperscript{1}\quad Yiren Zhao\textsuperscript{3}\quad Yongkui Yang\textsuperscript{4}\quad Junyu Long\textsuperscript{1}\\
Chenyang Jiang\textsuperscript{1}\quad Jianyu Chen\textsuperscript{1}\quad Ziyang Rao\textsuperscript{3}\quad Yandong Guo\textsuperscript{5}\quad Jie Liu\textsuperscript{1}\quad Jingyong Su\textsuperscript{1}\\
{\small \textsuperscript{1}Harbin Institute of Technology (hit.edu.cn)}\\
{\small \textsuperscript{2}The Hong Kong University of Science and Technology (ust.hk)}\\
{\small \textsuperscript{3}The Hong Kong University of Science and Technology (hkust-gz.edu.cn)}\\
{\small \textsuperscript{4}Shenzhen Institutes of Advanced Technology (siat.ac.cn)}\\
{\small \textsuperscript{5}AI\textasciicircum{}2 Robotics (ai2robotics.com)}}

\newcommand{\mypara}[1]{\vspace{0.1cm}\noindent\textbf{\textit{#1}}\hspace{0.05cm}}
\renewcommand{\vec}[1]{\boldsymbol{#1}}

\begin{document}
\maketitle
\addtocontents{toc}{\protect\setcounter{tocdepth}{-1}}
\begin{abstract}
Vision-language-action (VLA) models advance general robotic manipulation by integrating multimodal understanding with action generation. Flow matching action heads improve action prediction performance, while their repeated dense computations impose substantial computational and energy overhead on edge devices. Spiking-based methods alleviate this issue through event-driven discrete computation. However, they often rely on multi-valued representations to balance energy efficiency and information preservation, limiting their potential for further energy savings. In this paper, we explore the potential of the binary spiking network for velocity prediction in flow matching, propose SpikeFlowVLA, which combines a lightweight architecture with logical residual connections to further reduce computational cost and power consumption compared with multi-valued SNNs. To address information retention under binary representations, we design a gated suppressive residual (GSR) module, which preserves shortcut pathways while learning to selectively suppress responses, replacing residual amplitude accumulation with sparse binary transmission. Through this selective fusion, GSR reduces arithmetic energy by 95.15\% compared with a dense counterpart and by 69.57\% compared with additive fusion in multi-valued SNNs. Beyond energy efficiency, SpikeFlowVLA further achieves superior performance, with success rates of 97.2\% on LIBERO, 75.2\% on a five-task RoboCasa365 subset, and 85.0\% across four real-world humanoid manipulation tasks, outperforming both continuous-valued and spiking baselines.
\end{abstract}    
\section{Introduction}
\label{sec:intro}

\begin{figure}[t]
    \centering
    \includegraphics[width=\linewidth]{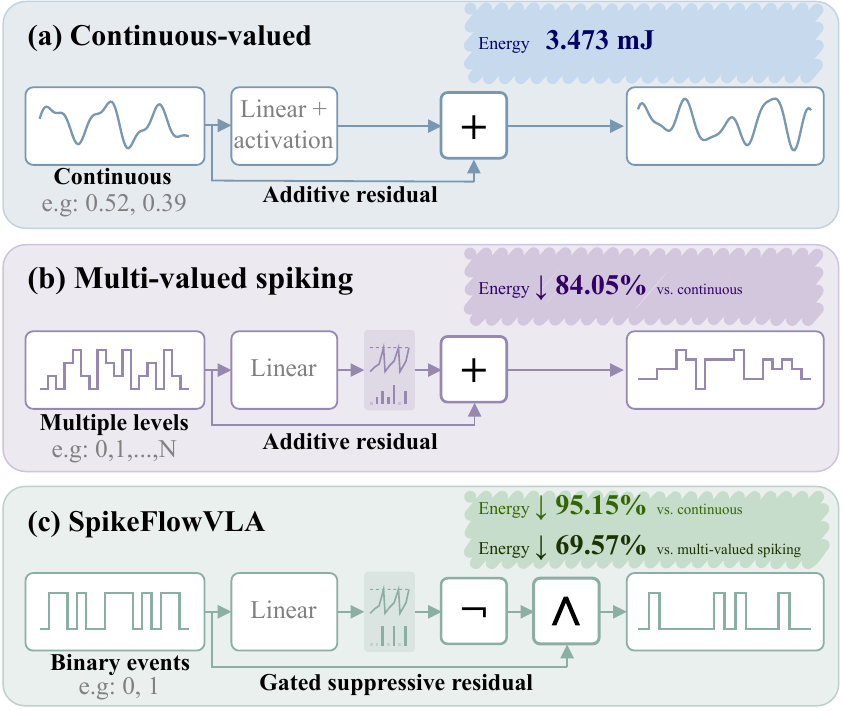}
    \caption{\textbf{Methodology overview and energy comparison.} (a)~Continuous addition. (b)~Multi-valued spike addition. (c)~Logic gating preserves binary transmission. The GSR module reduces estimated arithmetic energy per action chunk by 95.15\% versus the dense reference (3.473\,mJ) and 69.57\% versus multi-valued addition.}
    \label{fig:intro_comparison}
\end{figure}

Vision-language-action (VLA) models integrate visual perception~\cite{DBLP:conf/icml/RadfordKHRGASAM21,DBLP:journals/tmlr/OquabDMVSKFHMEA24}, language understanding~\cite{DBLP:journals/corr/abs-2302-13971,DBLP:conf/icml/DriessXSLCIWTVY23}, and action learning\cite{chi2025diffusion,zhao2023act}, advancing robots from task-specific policies toward language-guided generalist manipulation~\cite{kim2024openvla,black2024pi_0,brohan2023rt}. Existing VLA models generate actions through direct regression~\cite{kim2025oft}, autoregressive generation~\cite{kim2024openvla}, or iterative generation based on diffusion~\cite{wen2025diffusionvla,chi2025diffusion} or flow matching~\cite{black2024pi_0}. Among these, flow-matching methods such as $\pi_0$~\cite{black2024pi_0}, $\pi_{0.5}$~\cite{black2025pi}, and GR00T N1~\cite{bjorck2025gr00t} learn conditional velocity fields~\cite{lipman2023flow} to generate continuous action chunks, modeling multimodal action distributions while alleviating the inference overhead of token-by-token autoregressive decoding~\cite{black2025pi,pertsch2025fast}. This continuous generation combines action precision with behavioral diversity, benefiting high-frequency control and dexterous manipulation~\cite{black2024pi_0,liu2025rdt,zhang2025flowpolicy}.

However, flow-matching action heads generate action chunks through repeated velocity-field evaluations, accumulating dense computation over integration steps and imposing an energy burden on edge deployment. Conventional residual blocks also propagate continuous features through additive fusion, as shown in Fig.~\ref{fig:intro_comparison}(a). This motivates reducing the computational cost of repeated evaluations while preserving action-generation capability. To reduce these computational and energy costs, recent work has begun incorporating {spiking neural networks (SNNs)} into VLA action prediction~\cite{guo2026brain,wang2026spike,liu2026potlif}. {SNNs} transmit information through sparse events, offering a new avenue for reducing computation in action prediction and supporting low-energy deployment~\cite{roy2019towards}. Within VLA architectures, keeping the vision-language backbone intact preserves pretrained generalization, as its cost can be amortized via low-rate asynchronous execution and feature reuse~\cite{zhang2024hirt,shukor2025smolvla}. Conversely, spiking the high-frequency iterative action head converts dense evaluations into sparse event-driven operations, making this module well suited to neuromorphic hardware for energy-efficient edge deployment~\cite{davies2021advancing,schuman2022opportunities}.

NeuroVLA~\cite{guo2026brain} first introduced SNNs into VLA action decoding, using a brain-inspired hierarchy to support low-power action execution. PoT-LIF~\cite{liu2026potlif} builds on pretrained $\pi_{0.5}$, introducing event-driven computation into selected projections while retaining the original model architecture. However, representative spiking VLA methods still rely on non-binary representations to preserve information. For example, NeuroVLA~\cite{guo2026brain}, Spike-driven VLA~\cite{wang2026spike}, and PoT-LIF~\cite{liu2026potlif} all retain additive residual connections, and PoT-LIF additionally employs graded-amplitude spike encoding, as illustrated in Fig.~\ref{fig:intro_comparison}(b). These designs allow inter-block representations beyond 0 and 1, {\textit{retain multi-valued computation and transmission costs, limiting the energy-saving potential of binary event computation}}.

To further reduce computation and energy costs in action generation, we propose \textbf{SpikeFlowVLA}, which learns a conditional flow-matching velocity field with a lightweight spiking action head, reducing evaluation costs while preserving binary transmission between blocks. However, binary representations restrict the amplitude information conveyed by features, making effective information retention under this constraint essential. We therefore introduce the Gated Suppressive Residual (GSR) module, which replaces additive residual fusion with logical gating and guides the residual branch to selectively suppress shortcut responses, enabling effective feature selection while maintaining strictly binary activations throughout. As shown in Fig.~\ref{fig:intro_comparison}(c), this representation enables event-driven accumulation of active weights, reducing the estimated arithmetic energy of the GSR module by 95.15\% relative to a dimension-matched dense reference and by 69.57\% relative to additive fusion. In our experiments, GSR module achieves the best task performance, and visualizations further show that the nonzero activation fraction decreases with residual-block depth. These results indicate that \textit{learning to discard selected responses enables effective action generation with sparser internal activity}.

We evaluate SpikeFlowVLA on LIBERO~\cite{liu2023libero}, a five-task subset of RoboCasa365~\cite{nasiriany2026robocasa365}, and a humanoid robot, covering both simulated and real-world manipulation. Beyond energy efficiency, SpikeFlowVLA further improves task performance, outperforming both continuous-valued and existing SNN-based methods. Our main contributions are:
\begin{itemize}
\item We propose \textbf{SpikeFlowVLA}, a lightweight spiking flow-matching framework whose action head preserves binary communication between blocks, reducing repeated velocity-field evaluation costs.
\item We design the Gated Suppressive Residual (GSR) module, which selectively suppresses shortcut responses to enable effective feature selection while maintaining strictly binary activations throughout.
\item SpikeFlowVLA achieves success rates of 97.2\%, 75.2\%, and 85.0\% on LIBERO, a five-task RoboCasa365 subset, and four real-world manipulation tasks on a humanoid robot, respectively. The GSR module reduces estimated arithmetic energy by 95.15\% relative to a dimension-matched dense reference and by 69.57\% relative to additive fusion.
\end{itemize}
\begin{figure*}[t]
    \centering
    \includegraphics[trim=0bp 0bp 60bp 0bp,clip,width=\linewidth]{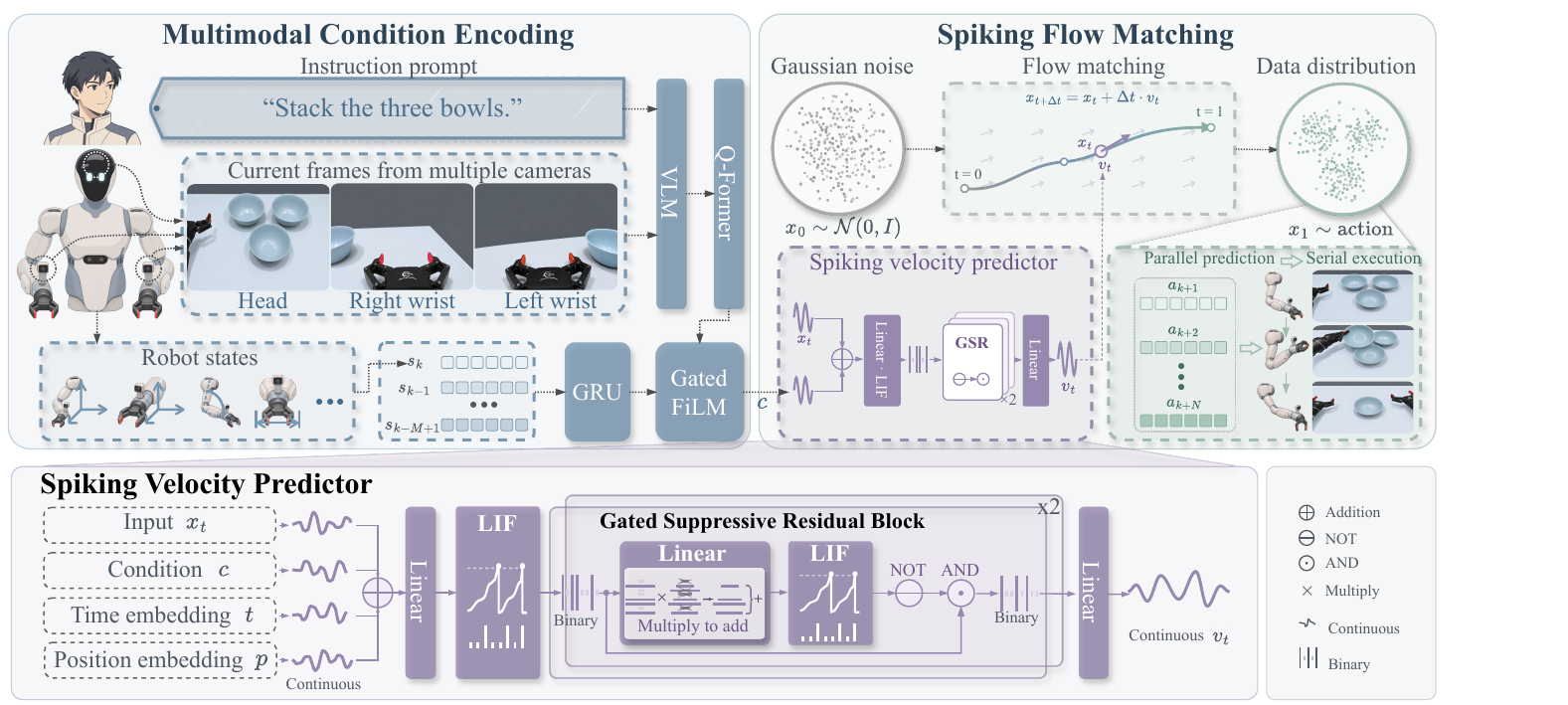}
    \caption{\textbf{Overview of SpikeFlowVLA.} Multimodal Condition Encoding fuses multimodal inputs, while Lightweight Spiking Flow Matching enables parallel multi-step action prediction through a Spiking Velocity Predictor with Gated Suppressive Residual connections. SpikeFlowVLA achieves parallel prediction of multiple future actions.}
    \label{fig:framework}
\end{figure*}

\section{Related Work}
\label{sec:related_work}

\mypara{VLA Models and Generative Action Prediction.}
Existing VLA models mainly adopt autoregressive, direct regression, diffusion, or flow-matching approaches. Autoregressive methods (e.g., OpenVLA~\cite{kim2024openvla}) suffer from sequential decoding and quantization errors, while direct regression (e.g., OpenVLA-OFT~\cite{kim2025oft}) enables parallel action prediction but lacks explicit multimodal distribution modeling. Diffusion methods~\cite{chi2025diffusion} model multimodal actions through iterative denoising, while flow matching~\cite{lipman2023flow}, adopted by $\pi_0$, $\pi_{0.5}$, and GR00T N1~\cite{black2024pi_0,black2025pi,bjorck2025gr00t}, generates continuous actions via learned velocity fields. However, repeated network evaluations incur substantial computational overhead, motivating lightweight spiking action heads.

\mypara{SNN and Spiking VLAs.}
SNNs convey information through sparse events, offering potential for low-energy computation~\cite{roy2019towards,maass1997networks,davies2018loihi}. Advances in surrogate-gradient learning~\cite{neftci2019surrogate,wu2018spatio,zhou2022spikformer,yao2023spike} and deep spiking networks~\cite{hu2021spiking,fang2021deep} have improved their trainability and representational capacity, supporting robotic action generation~\cite{sandamirskaya2022neuromorphic,tang2021deep}.

NeuroVLA~\cite{guo2026brain} employs a spiking residual action head, while Spike-driven VLA~\cite{wang2026spike} and DS-VLA~\cite{lyu2026dsvla} introduce spiking Transformers and inhibitory gating for action prediction. For iterative generation, Spiking Diffusion Policy~\cite{hou2024sdp} adopts a spiking U-Net, while PoT-LIF~\cite{liu2026potlif} incorporates graded-amplitude spikes into pretrained $\pi_{0.5}$. However, multi-valued activations arising from graded spikes or additive residuals increase computational costs. To address this, we propose a lightweight spiking flow-matching action head with two GSR blocks, inspired by IAND~\cite{fang2021deep}, preserving binary activations through selective suppression. Further related work is provided in Supp D.

\section{Method}
\label{sec:method}

% \subsection{Overview}
% %
% \label{sec:overview}

%为了进一步降低动作预测中的多幅值snn的功耗并提升性能，我们提出了SpikeFlowVLA。同图2所示，本方法首先经过Multimodal Condition Encoding：将用户指令，相机视觉内容和机器人的历史状态进行跨模态特征融合，构建后续所需的条件输入；其次，我们构建了Lightweight Spiking Flow Matching: 基于严格二值的轻量化网络进行速度预测，来训练flow matching实现多动作步的并行预测；最后，在脉冲过程中，我们进一步设计Logic Gated Residual Module:在完全二值的情况下，通过逻辑门控实现残差融合，并引导残差分支抑制捷径通路中的响应，从而实现高效的信息筛选。
To further reduce the power consumption of multi-valued SNNs for action prediction while improving performance, we propose \textbf{SpikeFlowVLA}. As illustrated in Fig.~\ref{fig:framework}, \textbf{Multimodal Condition Encoding} integrates user instructions, camera observations, and historical robot states through cross-modal feature fusion to construct conditions. Then, \textbf{Lightweight Spiking Flow Matching} enables parallel prediction of multi-step actions. Specifically, we design a \textbf{Spiking Velocity Predictor} for denoising and introduce a \textbf{Gated Suppressive Residual} mechanism to preserve effective feature selection under binary activations.

% As shown in Fig.~\ref{fig:framework}, SpikeFlowVLA consists of multimodal condition encoding and spiking flow-matching action generation. The former extracts vision-language features and incorporates robot states to construct action conditions. Guided by these conditions, the latter learns a conditional velocity field to generate future action chunks. First, we design a lightweight spiking velocity predictor with only two computational blocks, aiming to reduce the cost of repeated velocity-field evaluations through a shallow architecture and binary hidden representations. Second, to retain useful information under binary communication, we introduce a suppressive residual structure into the spiking velocity predictor. It preserves shortcut pathways while learning to selectively suppress responses, avoiding multivalued representations from additive fusion and supporting continuous action generation through sparse internal activity.
%

%
\subsection{Multimodal Condition Encoding}
\label{sec:MultimodalConditionEncoding}

% 本模块需要将多模态输入进行有效融合形成后续动作预测所需的条件信息。follow NeuroVLA，我们将整体的信息融合分为两个阶段：阶段1通过VLM对齐并整合视觉-文本，并利用qformer在进行信息压缩的同时，学习其中与动作有关的内容；阶段2，使用GRU作为显式的时序记忆，对前M个动作的状态进行编码，随后借助gated FiLM实现轻量化的模态融合，快速且稳定的输出条件信息c。

This module effectively fuses multimodal inputs to construct conditional representations for subsequent action prediction. Following NeuroVLA~\cite{guo2026brain}, we divide the multimodal fusion into two parts. See Supp A for more details.

\mypara{Visual and text features:}
We employ a VLM to align and integrate user instruction and camera observations, followed by a Q-Former to compress the multimodal representations and extract action-relevant features.

% We follow the cortical and cerebellar modules of NeuroVLA~\cite{guo2026brain} to construct multimodal conditions for the spiking flow-matching action head. The former extracts vision-language semantic features {using a vision-language model (VLM) and a Querying Transformer (Q-Former)}, while the latter incorporates robot-state history {through a gated recurrent unit (GRU) and gated feature-wise linear modulation (FiLM)} for conditional modulation, providing task and motion context for action generation.
%

Specifically, given the multi-camera visual input $\{V_k^i\}_{i=1}^{N_c}$ at action step $k$ and the task instruction $I$, $V_k^i$ denotes the current frame captured by camera $i$, and $N_c$ is the total number of cameras. The VLM encoder $\mathcal E$ first jointly encodes these inputs. The Q-Former $\mathcal Q$~\cite{li2023blip} then aggregates task-relevant information through learnable queries to obtain the semantic features:
\begin{equation}
    \mathbf z_k=\mathcal Q\!\left(\mathcal E\!\left(\{V_k^i\}_{i=1}^{N_c},I\right)\right).
    \label{eq:cortical_encoding}
\end{equation}

\mypara{Action features:}
We employ a GRU~\cite{cho2014learning} as an explicit temporal memory to encode the robot states over the previous $M$ action steps, followed by gated FiLM~\cite{perez2018film} for lightweight modality fusion, efficiently producing stable condition $\vec{c}$:
\begin{equation}
\mathbf c_k=\operatorname{FiLM}\!\left(\mathbf z_k,\operatorname{GRU}\!\left(\mathbf s_{k-M+1:k}\right)\right),
\label{eq:cerebellar_conditioning}
\end{equation}
where $\mathbf s_{k-M+1:k}$ denotes the proprioceptive states over the recent $M$ action steps, with each state $\mathbf s_k\in\mathbb R^{{D}}$ obtained from the robot's onboard sensors and containing information such as joint angles and gripper opening, where ${D}$ is the state dimension. The resulting condition $\mathbf c_k$ combines task semantics with robot states to guide action prediction in the subsequent spiking flow-matching.

% 加一段neurovla的联系，分析

\subsection{Lightweight Spiking Flow Matching}
\label{sec:LightweightSpikingFlowMatching}

To reduce computational cost and power consumption, we design a lightweight action head that employs a spiking network as the velocity predictor, rather than the multi-valued representations commonly used in SNNs.

\mypara{Parallel action prediction.}
Given the condition $c$ (omit the action step index $k$ for simplicity), we employ flow matching~\cite{lipman2023flow} for parallel $N$-step action prediction. During training, the action chunk $\vec{a}$ is the data destination $\mathbf x_1=\mathbf a_{k+1:k+N}\in\mathbb R^{N\times {D}}$, where $N$ is the action chunk length. We sample standard Gaussian noise of the same shape as the noise starting point $\mathbf x_0=\boldsymbol\epsilon$, with $\boldsymbol\epsilon\sim\mathcal N(\mathbf0,\mathbf I)$, and flow time $t\sim\mathcal U(0,1)$ to construct the intermediate action chunk $\mathbf x_t=(1-t)\mathbf x_0+t\mathbf x_1$ and its target velocity $\frac{\mathrm d\mathbf x_t}{\mathrm dt}=\mathbf x_1-\mathbf x_0$.

% Given multimodal condition features ${\mathbf c}$, we use flow matching{、 to learn a conditional velocity field from Gaussian noise to continuous action chunks. The predicted velocity is

% \begin{equation}
% \mathbf v_t=\mathbf v_\theta(\mathbf x_t,{\mathbf c},t).
% \label{eq:fm_velocity}
% \end{equation}

% %
% During training, the action chunk $\vec{a}$ is the data destination $\mathbf x_1=\mathbf a_{k+1:k+N}\in\mathbb R^{N\times {D}}$, where $N$ is the predicted action chunk length. We sample standard Gaussian noise of the same shape as the noise starting point $\mathbf x_0=\boldsymbol\epsilon$, with $\boldsymbol\epsilon\sim\mathcal N(\mathbf0,\mathbf I)$, and flow time $t\sim\mathcal U(0,1)$ to construct the intermediate action chunk and its target velocity

% \begin{equation}
% \mathbf x_t=(1-t)\mathbf x_0+t\mathbf x_1,
% \qquad
% \frac{\mathrm d\mathbf x_t}{\mathrm dt}=\mathbf x_1-\mathbf x_0.
% \label{eq:fm_path}
% \end{equation}

Our objective is to train a lightweight network as the velocity predictor $\mathbf v_\theta(\mathbf x_t,{\mathbf c},t)$ under the following constraints:
\begin{equation}
\mathcal L_{\mathrm{FM}}(\theta)
=\mathbb E_{\mathbf x_0,\mathbf x_1,t,{\mathbf c}}
\left[
\left\|\mathbf v_\theta(\mathbf x_t,{\mathbf c},t)-(\mathbf x_1-\mathbf x_0)\right\|_F^2
\right].
\label{eq:fm_loss}
\end{equation}

% This objective trains the predictor to learn a velocity field that progressively transports noisy action chunks toward the demonstration action distribution under multimodal conditioning.

In inference, we perform $K$ iterative Euler timesteps, $\mathbf x_{t+\Delta t}
=\mathbf x_t+\Delta t\,\mathbf v_\theta(\mathbf x_t,{\mathbf c},t),
\Delta t=\frac{1}{K}$, to predict $x_1$, yielding action chunks for next $N$ action steps $\mathbf a_{k+1:k+N}$ in parallel. Compared with autoregressive action generation, it enables parallel prediction, potentially reducing action generation latency.

\mypara{Velocity predictor.}
To reduce computational cost and power consumption, we design a lightweight spiking network to predict the velocity $v_\theta(\mathbf x_t,{\mathbf c},t)$, with details provided in Sec.~\ref{sec:BinaryVelocityPredictor} and Sec.~\ref{sec:GatedSuppressiveResidual}.

% \begin{equation}
% \mathbf x_{t+\Delta t}
% =\mathbf x_t+\Delta t\,\mathbf v_\theta(\mathbf x_t,{\mathbf c},t),
% \quad \Delta t=\frac{1}{K}.
% \label{eq:fm_euler}
% \end{equation}

% Each integration step updates all $N$ action positions in parallel, yielding the final continuous action chunk $\mathbf x_1$. Since this process requires repeated velocity-field evaluations, we further design a lightweight spiking velocity predictor to reduce the computational cost of action generation.

\subsection{Spiking Velocity Predictor}
\label{sec:BinaryVelocityPredictor}

Our velocity predictor incorporates lightweight optimizations into both the primary conditioning mechanism and the network backbone.
As illustrated in the Fig.~\ref{fig:framework}, considering network depth and hidden representations, we adopt a shallow architecture with only two computational blocks and inject condition at an early stage. Combined with the Gated Suppressive Residual mechanism introduced in Sec.~3.4, this design improves feature selection and achieves a better balance between power consumption and performance.

% Specifically, we design a lightweight spiking velocity predictor by considering both network depth and hidden representations. As shown in Fig.~\ref{fig:framework}, we use a shallow architecture with only two computational blocks and suppressive residual connections to preserve binary transmission between blocks. Given an intermediate action chunk $\mathbf x_t$, multimodal conditions $\mathbf c$, and flow time $t$, the predictor performs condition fusion, spike encoding, and feature transformation, followed by continuous readout to obtain the velocity $\mathbf v_t$.

\mypara{Feature Fusion.}
The velocity predictor $v_{\theta}$ takes the condition $\vec{c}$, the noisy action chunk $\vec{x}_t$, and the current timestep $t$ as inputs.
We inject condition before the backbone while incorporating temporal embeddings and positional information of the robot states.

% We map the intermediate action chunk, multimodal conditions, and flow-time encoding into a shared hidden space and add positional embeddings. Layer normalization (LN) and a linear mapping then produce the fused features

Specifically, we project them into a shared hidden space for fusion, followed by a linear projection to enhance cross-position interactions:
\begin{equation}
\begin{aligned}
\mathbf x'_t=\mathcal F_x(\mathbf x_t)+\mathcal F_c(\mathbf c)+\mathcal F_t(\phi(t))+\mathbf p,
\end{aligned}
\label{eq:fm_input}
\end{equation}
where $\mathbf x'_t$ is fused feature, $\phi$ is Fourier encoding, $\mathcal F_x,\mathcal F_c,\mathcal F_t$ are the corresponding linear mappings, and $\mathbf p$ denotes learnable positional embeddings.

This fusion strategy avoids the quadratic complexity of attention mechanisms and better aligns with the additive operations of spiking networks. Experiments in Sec.~\ref{sec:head_architecture}  demonstrate that it achieves better performance while reducing power consumption.

\mypara{Spiking backbone.}
In this network, we apply the Leaky Integrate-and-Fire (LIF)~\cite{maass1997networks} operation $\mathcal B$ to the input $\mathbf x'_t$ and intermediate outputs of each block for spike discretization: $\tilde{\mathbf x}_t=\mathcal B(\mathbf x'_t)$.
LIF neurons perform spike encoding through membrane-potential accumulation, threshold firing, and delayed reset, the process is:
\begin{equation}
\begin{aligned}
\mathbf u_t^{\,j}
&=\lambda\mathbf u_t^{\,j-1}+\mathbf x'_t-\delta\,\mathbf o_t^{\,j-1},\\
\mathbf o_t^{\,j}
&=\mathcal H\!\left(\mathbf u_t^{\,j}-\delta\right).
\end{aligned}
\label{eq:lif_spike}
\end{equation}
where $j$ is the discrete update index, $\lambda$ is the decay factor, $\delta$ is the firing threshold, $\mathcal H$ is the element-wise Heaviside function, $\mathbf u_t^{\,j}$ is the membrane potential at $j$-th update, $\vec{o_t}$ is the final output of LIF operation $\mathcal B$. The emitted binary spikes form the module output $\tilde{\mathbf x}_t$ and serve as input to the subsequent computational blocks.

The spiking features pass through only two Gated Suppressive Residual blocks while remaining binary throughout, followed by LayerNorm and a linear projection to produce final continuous velocity predictions. This shallow binary architecture significantly reduces the power consumption of the action head. As shown in Fig.~\ref{fig:intro_comparison}, our method reduces power consumption by over 95\% compared with a continuous-valued network of the same parameter count and by nearly 70\% compared with a multi-valued SNN.

% The binary spikes then pass through only two computational blocks, preserving binary transmission between blocks, followed by layer normalization and linear readout to obtain the continuous velocity $\mathbf v_t$ for updating the action chunk. This shallow architecture reduces repeated velocity-evaluation costs, while the residual connections support selective information transmission under the binary constraint. Their design is introduced in the next section.

\subsection{Gated Suppressive Residual}
\label{sec:GatedSuppressiveResidual}

Preserving information useful for action generation is crucial in a shallow spiking network. Conventional additive residuals preserve shortcut information but produce multivalued representations, breaking binary communication between blocks. We therefore propose Gated Suppressive Residual (GSR), which employs logical operations to preserve shortcut information while maintaining binary activations and guides the residual branch to suppress the shortcut pathway for effective feature selection.

Specifically, GSR replaces additive residual connections with logical operations, ensuring closure within the binary domain by preserving binary-valued inputs and outputs.

We adopt NOT and AND operations for residual connections, where the negated residual branch acts as a suppressive gate to selectively filter shortcut features, rather than introduce additional activations as in OR-based residuals:
\begin{equation}
\mathcal G(\tilde{\mathbf x}_t)
=\tilde{\mathbf x}_t\odot
\left[{\ominus\,}\mathcal B\!\left({\mathbf w}\tilde{\mathbf x}_t+\mathbf b\right)\right].
\label{eq:and_residual}
\end{equation}

The residual branch consists of a linear layer, where ${\mathbf w}$ and $\mathbf b$ denote its weight matrix and bias, $\mathcal B$ is LIF, $\mathcal G$ is the output of gated residual. $\ominus$ denotes elementwise logical negation and the $\odot$ denotes intersection operation. This operation applies logical AND to the shortcut and the complemented residual branch, preserving binary information transmission through selective response suppression.

For the binary input $\tilde{\mathbf x}_t$ at a single action position, the linear operation in the residual branch can be written as:
\begin{equation}
\begin{aligned}
\mathbf w\tilde{\mathbf x}_t+\mathbf b ={\sum_i}\mathbf w_{:,i}\tilde{x}_{t,i}+\mathbf b =\sum_{i:\,\tilde{x}_{t,i}=1}\mathbf w_{:,i}+\mathbf b.
\end{aligned}
\label{eq:event_accumulation}
\end{equation}
On hardware supporting event-driven computation, matrix multiplication can be implemented by accumulating active weights and skipping inactive inputs, thereby reducing arithmetic energy consumption.

\mypara{Analysis.}
To reduce spiking activity and energy consumption without sacrificing performance, GSR shifts the residual branch from feature accumulation to selective spike suppression, retaining task-relevant information. Inspired by the IAND operator in SEW-ResNet~\cite{fang2021deep}, which was introduced to support identity mapping in deep spiking networks, we incorporate this binary gating principle into a lightweight GSR module tailored for the shallow VLA flow-matching action head using a single linear projection.

Specifically, the shortcut preserves the fused representations, while the residual acts as a learnable filter via the binary gating in Eq.~\eqref{eq:and_residual}. Unlike additive residuals, this suppressive gating masks active shortcut spikes from $1$ to $0$ without introducing new spikes from $0$ to $1$. It preserves binary transmission and progressively sparsifies internal firing activity, directly reducing synaptic operations and arithmetic energy cost. Compared with multi-valued addition, GSR achieves higher task success (Table~\ref{tab:act5_logic}), lower nonzero activation rates (Fig.~\ref{fig:module_activity}), and lower arithmetic energy consumption (Sec.~\ref{sec:efficiency}). See Supp A for more analysis.
\section{Experiments}
\label{sec:supp_experiments}

\subsection{Experimental Setup}
\label{sec:experiment_setup}
Complete details on the experimental setup, datasets, real-world scenarios, and evaluation metrics are provided in Supp~B.1.

\mypara{Datasets.}
We evaluate SpikeFlowVLA on LIBERO, RoboCasa365, and real-world robotic tasks. LIBERO~\cite{liu2023libero} includes 40 tasks across four suites, with 7-dimensional actions predicted over 8 steps. For RoboCasa365~\cite{nasiriany2026robocasa365}, we select five tasks (CBL, CSM, NK, OD, and TOM), predicting 12-dimensional actions over 16 steps. Real-world evaluation covers four humanoid robot tasks: bowl stacking, can placement, barcode scanning, and inter-arm object handover. The policy predicts 16-step action chunks, executes the first 8 steps, and replans at a target action-command frequency of 10 Hz. 

\mypara{Implementation details.}
LIBERO uses Qwen2.5-VL-3B-Instruct~\cite{bai2025qwen25vl}, while the RoboCasa365 subset and real-world experiments use Qwen3-VL-4B-Instruct~\cite{bai2025qwen3vl}, with 8, 16, and 16 Q-Former queries, respectively. Across these settings, the number of cameras $N_c$ is 2, 3, and 3, the state-history length $M$ is 16, 16, and 8, and the predicted action-chunk length $N$ is 8, 16, and 16, respectively. The velocity predictor has hidden dimension 1536 and two GSR blocks, and performs $K=10$ Euler integration steps. The models are trained for 50,000, 70,000, and 30,000 steps, respectively.

\mypara{Evaluation protocol.}
We evaluate simulation tasks with a fixed random seed, using 50 episodes per task, totaling 2,000 and 250 episodes per round for LIBERO and the RoboCasa365 subset, respectively, and report average task success rates. Real-world evaluation covers barcode scanning, object handover followed by placement, bowl stacking, and placing an object beside a pot. We conduct 10 trials per task, totaling 40 trials, and report per-task success rates and the average across the four tasks.

\begin{figure*}[t]
\centering
\includegraphics[width=\textwidth]{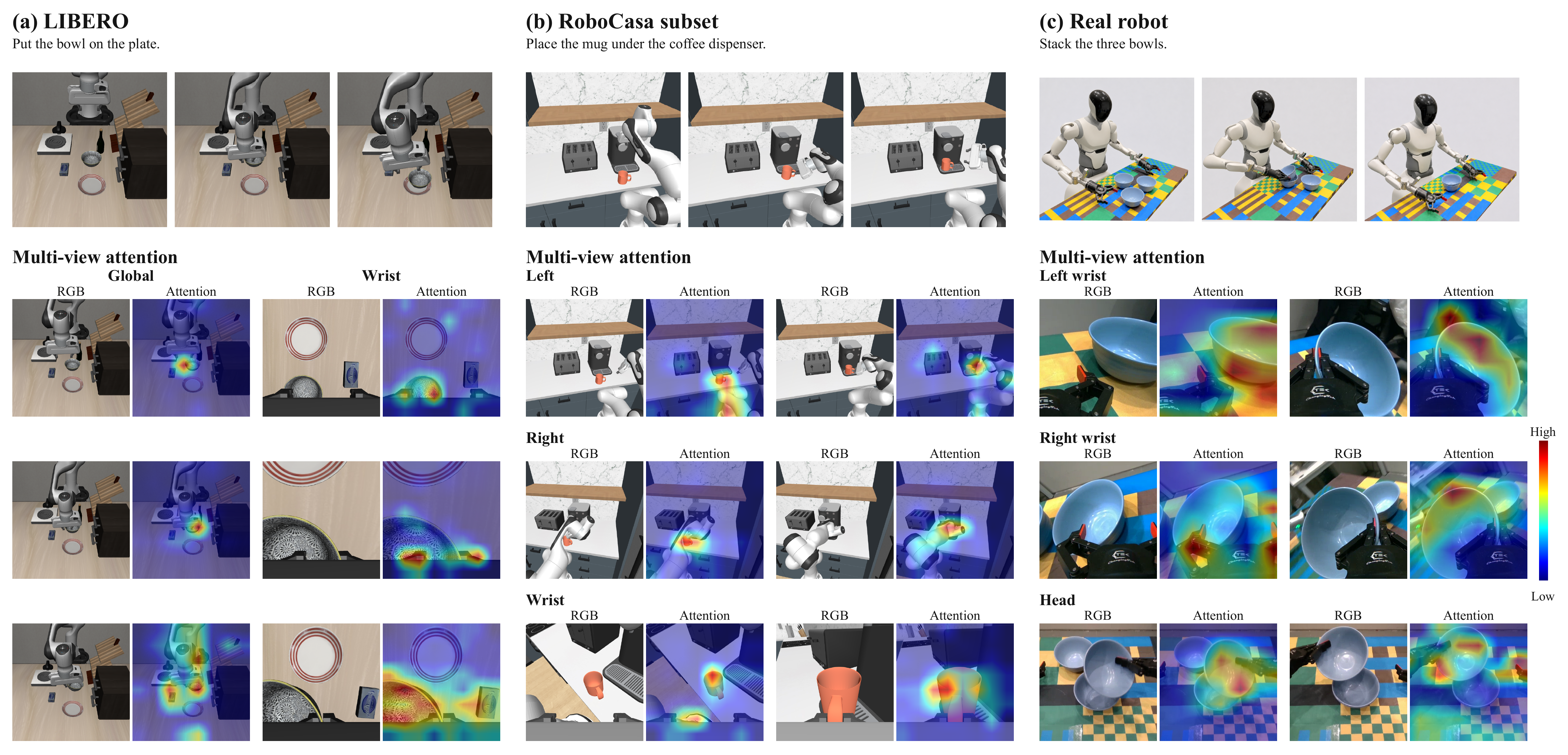}
\caption{\textbf{Qualitative results on LIBERO, the RoboCasa365 subset, and a humanoid robot.} (a) Bowl placement on a plate. (b) Mug placement under a coffee dispenser (c) Real-world three-bowl stacking. Each panel shows task execution above the corresponding multi-view observations and Q-Former cross-attention maps. Additional analyses and visualizations are provided in Supp~B.3 and Supp~C.}
\label{fig:iand_qualitative}
\end{figure*}

\subsection{Main Results}
Our main experiments cover two simulation benchmarks, LIBERO and a RoboCasa365 subset, as well as four real-world robotic tasks.

\begin{table}[!tb]
\centering
\footnotesize
\setlength{\tabcolsep}{1.5pt}
\renewcommand{\arraystretch}{1.15}
\caption{\textbf{Comparison of Task Success Rates (\%) on LIBERO.} ANN denotes continuous-valued baselines, while SNN denotes multi-valued spiking baselines. Bold indicates the best value.}
\label{tab:libero_public_baselines}
\begin{tabular*}{\columnwidth}{@{}c@{\hspace{4pt}}l@{\extracolsep{\fill}}rrrrr@{}}
\toprule
{Type} & Method & Spatial & Object & Goal & Long & Avg. \\
\midrule
\multirow{4}{*}{\rotatebox[origin=c]{90}{{\textbf{ANN}}}}
 & ACT~\cite{zhao2023act}\,\textquoteright{}23 & 77.90 & 58.60 & 70.30 & 48.00 & 63.70 \\
 & $\pi_0$~\cite{black2024pi_0}\,\textquoteright{}25 & 96.80 & 98.80 & 95.80 & 85.20 & 94.15 \\
 & Qwen-GR00T~\cite{starvla2026codebase}\,\textquoteright{}26 & 97.80 & 98.80 & 97.40 & 92.00 & 96.50 \\
 & $\pi_{0.5}$~\cite{black2025pi}\,\textquoteright{}25 & {\textbf{98.80}} & 98.20 & {98.00} & 92.40 & 96.85 \\
\midrule
\multirow{4}{*}{\rotatebox[origin=c]{90}{{\textbf{SNN}}}}
 & DS-VLA~\cite{lyu2026dsvla}\,\textquoteright{}26 & 89.80 & 98.60 & 94.60 & 83.40 & 91.60 \\
 & Spike-driven VLA~\cite{wang2026spike}\,\textquoteright{}26 & {95.00} & {95.40} & {96.60} & {82.40} & {92.40} \\
 & NeuroVLA~\cite{guo2026brain}\,\textquoteright{}26 & 90.00 & 99.00 & 96.00 & \textbf{95.00} & 95.00 \\
\cmidrule(l){2-7}
 & {\textbf{SpikeFlowVLA (Ours)}} & 97.80 & \textbf{99.20} & \textbf{98.40} & 93.40 & \textbf{97.20} \\
\bottomrule
\end{tabular*}
\end{table}

\mypara{LIBERO.}
As shown in Tab.~\ref{tab:libero_public_baselines}, SpikeFlowVLA achieves the highest average success rate of 97.20\% on LIBERO. Compared with continuous ANN-based methods, our lightweight binary-spiking architecture achieves comparable or even superior performance, surpassing $\pi_0$, $\pi_{0.5}$, and Qwen-GR00T by 3.05\%, 0.35\%, and 0.70\%, respectively. Among SNN-based methods, SpikeFlowVLA achieves the highest average success rate, outperforming the baseline, NeuroVLA, by 2.20\%. Moreover, it achieves the best results on Object (99.20\%) and Goal (98.40\%), while remaining competitive on Spatial and Long. These results demonstrate that our lightweight binary-spiking action head preserves the performance of continuous-valued models while advancing the performance of SNN-based VLAs.

Fig.~\ref{fig:iand_qualitative}(a) shows bowl placement on a plate and complementary information from global and wrist views for spatial localization and local manipulation. The Q-Former attention heatmaps of SpikeFlowVLA accurately highlight the target objects for grasping, demonstrating alignment between visual attention and action targets.

\begin{table}[!tb]
\centering
\footnotesize
\setlength{\tabcolsep}{1.5pt}
\renewcommand{\arraystretch}{1.15}
\caption{\textbf{Comparison of Task Success Rates (\%) on RoboCasa365.} We select a representative subset of five tasks (CBL, CSM, NK, OD, and TOM) for evaluation.}
\label{tab:act5_baselines}
\begin{tabular*}{\columnwidth}{@{}c@{\hspace{4pt}}l@{\extracolsep{\fill}}rrrrrr@{}}
\toprule
{Type} & Method & CBL & CSM & NK & OD & TOM & Avg.\\
\midrule
\multirow{3}{*}{\rotatebox[origin=c]{90}{{\textbf{ANN}}}}
 & ACT\,\textquoteright{}23 & 14.0 & 52.0 & 14.0 & 70.0 & 74.0 & 44.8\\
 & $\pi_0$\,\textquoteright{}25 & \textbf{38.0} & 66.0 & 42.0 & \textbf{98.0} & 94.0 & 67.6 \\
 & Qwen-GR00T\,\textquoteright{}26 & 34.0 & \textbf{74.0} & 56.0 & 94.0 & 84.0 & 68.4\\
\midrule
\multirow{2}{*}{\rotatebox[origin=c]{90}{{\textbf{SNN}}}}
 & NeuroVLA\,\textquoteright{}26 & 4.0 & 56.0 & 84.0 & 74.0 & 48.0 & 53.2\\
\cmidrule(l){2-8}
 & \textbf{SpikeFlowVLA (Ours)} & 34.0 & 60.0 & \textbf{92.0} & 90.0 & \textbf{100.0} & \textbf{75.2} \\
\bottomrule
\end{tabular*}
\end{table}

\mypara{RoboCasa365.}
As shown in Tab.~\ref{tab:act5_baselines}, SpikeFlowVLA achieves the highest success rate of 75.2\% on the RoboCasa365 subset. Compared with continuous ANN baselines, our SpikeFlowVLA surpasses Qwen-GR00T by 6.8\%. More notably, SpikeFlowVLA outperforms the SNN-based NeuroVLA by 22.0\%, showing a substantially larger performance advantage than on LIBERO. 
% On individual tasks, it achieves success rates of 92.0\%, 90.0\%, and 100.0\% on NavigateKitchen, OpenDrawer, and TurnOnMicrowave, respectively. 
It achieves the highest success rates on NavigateKitchen and TurnOnMicrowave, reaching 92.0\% and 100.0\%, respectively.
These results further highlight the effectiveness of our binary-spiking action head across diverse robotic tasks.

% We evaluate SpikeFlowVLA against existing methods on the RoboCasa365 subset, as shown in Table~\ref{tab:act5_baselines}. SpikeFlowVLA achieves an average success rate of 75.2\%, exceeding Qwen-GR00T (68.4\%) by 6.8 percentage points. Its success rates on NavigateKitchen, OpenDrawer, and TurnOnMicrowave reach 92.0\%, 90.0\%, and 100.0\%, respectively. 

Fig.~\ref{fig:iand_qualitative}(b) illustrates the task of placing a mug under the coffee dispenser, where the attention highlights the mug and gripper. This indicates that SpikeFlowVLA focuses on task-relevant objects and manipulation regions, demonstrating alignment between visual attention and robotic actions.

\begin{table}[!tb]
\centering
\footnotesize
\setlength{\tabcolsep}{2pt}
\renewcommand{\arraystretch}{1.18}
\caption{\textbf{Comparison of Task Success Rates (\%) on real-world tasks.} All models are evaluated under identical real-world robotic conditions.}
\label{tab:real_world_results}
\begin{tabular*}{\columnwidth}{@{\extracolsep{\fill}}lccccc@{}}
\toprule
{Method} & {\shortstack{Barcode\\scanning}} & {\shortstack{Handover\\\& placement}} & {\shortstack{Bowl\\stacking}} & {\shortstack{Beside\\pot}} & {Avg.} \\
\midrule
{$\pi_{0.5}$~\cite{black2025pi}} & {60.0} & {60.0} & {\textbf{90.0}} & {\textbf{100.0}} & {77.5} \\
{\textbf{SpikeFlowVLA (Ours)}} & {\textbf{80.0}} & {\textbf{80.0}} & {\textbf{90.0}} & {90.0} & {\textbf{85.0}} \\
\bottomrule
\end{tabular*}
\end{table}

\mypara{Real-world results.}
\label{sec:real_world_results}
As shown in Table~\ref{tab:real_world_results}, we evaluate SpikeFlowVLA against the continuous-valued $\pi_{0.5}$ baseline on four real-world robotic tasks, with 10 trials per task. SpikeFlowVLA achieves an average success rate of 85.0\% (34/40), outperforming $\pi_{0.5}$ (77.5\%, 31/40) by 7.5\%. Notably, it improves success rates by 20.0\% on both Barcode Scanning and Handover \& Placement, demonstrating strong performance in complex manipulation and bimanual coordination. It also matches $\pi_{0.5}$ on Bowl Stacking with a 90.0\% success rate. These results validate the practical effectiveness of our lightweight binary-spiking action head, achieving superior real-world manipulation performance despite its reduced computational complexity.

% We compare SpikeFlowVLA with $\pi_{0.5}$ on four real-world tasks, including barcode scanning, object handover followed by placement, bowl stacking, and placing an object beside a pot, with 10 trials per task, as shown in Table~\ref{tab:real_world_results}. The $\pi_{0.5}$ baseline succeeds in 6, 6, 9, and 10 trials across the four tasks, respectively, achieving an overall success rate of 77.5\% (31/40). SpikeFlowVLA achieves success rates of 80.0\%, 80.0\%, 90.0\%, and 90.0\%, respectively, with an overall success rate of 85.0\% (34/40), exceeding the baseline by 7.5 percentage points. 
% Figure~\ref{fig:iand_qualitative}(c) shows three-bowl stacking on the humanoid robot, with head and wrist attention maps highlighting the bowls and gripper interaction regions.

Figure~\ref{fig:iand_qualitative}(c) illustrates three-bowl stacking on a humanoid robot in a cluttered real-world environment. The head and wrist attention maps capture complementary global and local visual cues, respectively, highlighting the model's ability to extract task-relevant information from multiple viewpoints despite complex backgrounds.

\subsection{Ablation Study}
\begin{table}[!tb]
\centering
\footnotesize
\setlength{\tabcolsep}{1.5pt}
\renewcommand{\arraystretch}{1.12}
\caption{\textbf{Core component ablation on RoboCasa365 subset.} Values are success rates (\%).}
\label{tab:act5_ablation}
\begin{tabular*}{\columnwidth}{@{\extracolsep{\fill}}lrrrrrr@{}}
\toprule
{Variant} & CBL & CSM & NK & OD & TOM & {Avg.} \\
\midrule
{w/o Spiking} & {26.0} & {\textbf{74.0}} & {\textbf{92.0}} & 86.0 & {76.0} & {70.8} \\
{w/o GSR} & 4.0 & 40.0 & 88.0 & 62.0 & 52.0 & 49.2 \\
{\textbf{SpikeFlowVLA (Ours)}} & {\textbf{34.0}} & {60.0} & \textbf{92.0} & {\textbf{90.0}} & {\textbf{100.0}} & {\textbf{75.2}} \\
\bottomrule
\end{tabular*}
\end{table}

\label{sec:component_contribution}

We conduct ablation studies on RoboCasa365, with additional ablations and analyses provided in Supp~B.3.

We separately ablate the proposed lightweight spiking design and the GSR module.
We compare SpikeFlowVLA with a continuous residual MLP and a spiking predictor without residual connections, as shown in Tab.~\ref{tab:act5_ablation}. Retaining spiking while removing residual connections (w/o GSR) reduces the average success rate from 75.2\% to 49.2\%, a drop of 26.0\%. This indicates that plain spiking computation is sensitive to discretization loss and optimization degradation without shortcut pathways to preserve binary features. Moreover, SpikeFlowVLA outperforms the continuous residual MLP (w/o Spiking) by 4.4\% (75.2\% vs.\ 70.8\%), showing that the combination of binary spiking and GSR does not merely compensate for quantization. Rather, preserving shortcut information while applying binary suppressive gating introduces an effective structural prior for action generation.

\subsection{Architectural Effectiveness}
\label{sec:head_architecture}
\begin{table}[!tb]
\centering
\footnotesize
\setlength{\tabcolsep}{1pt}
\renewcommand{\arraystretch}{1.18}
\caption{\textbf{Comparison of Conditioning Architectures on the RoboCasa365 Subset without spiking.}}
\label{tab:head_architecture_design}
\begin{tabular*}{\columnwidth}{@{\extracolsep{\fill}}clrrrrrr@{}}
\toprule
Type & Architecture & {CBL} & {CSM} & {NK} & {OD} & {TOM} & Avg. \\
\midrule
\multirow{2}{*}{\rotatebox[origin=c]{90}{\textbf{MLP}}}
 & MLP & {\textbf{32.0}} & {60.0} & {92.0} & {86.0} & {\textbf{86.0}} & \textbf{71.2} \\
 & Residual MLP & {26.0} & {\textbf{74.0}} & {92.0} & {86.0} & {76.0} & 70.8 \\
\midrule
\multirow{3}{*}{\rotatebox[origin=c]{90}{\textbf{DiT}}}
 & Self-Attention & {8.0} & {64.0} & {\textbf{100.0}} & {\textbf{90.0}} & {\textbf{86.0}} & 69.6 \\
 & Cross-Attention & {8.0} & {22.0} & {96.0} & {66.0} & {26.0} & 43.6 \\
 & Joint-Attention & {8.0} & {32.0} & {94.0} & {48.0} & {14.0} & 39.2 \\
\bottomrule
\end{tabular*}
\end{table}

\mypara{Condition injection.}
To identify a suitable foundation for a lightweight action head, we compare MLP and diffusion Transformer (DiT) and examine different conditioning mechanisms within DiT, as shown in Tab.~\ref{tab:head_architecture_design}. All configurations use continuous flow-matching predictors with same blocks. The MLP and residual MLP use additive conditioning, while DiT incorporates conditions through additive fusion followed by self-attention, cross-attention, or joint-attention. The MLP and residual MLP achieve average success rates of 71.2\% and 70.8\%, respectively, exceeding the three DiT configurations at 69.6\%, 43.6\%, and 39.2\%. Under the current task and training settings, these results indicate that a simple MLP can effectively exploit conditioning information, supporting its use as the foundation for a lightweight spiking velocity predictor.

\begin{figure}[!tb]
\centering
\includegraphics[width=\columnwidth]{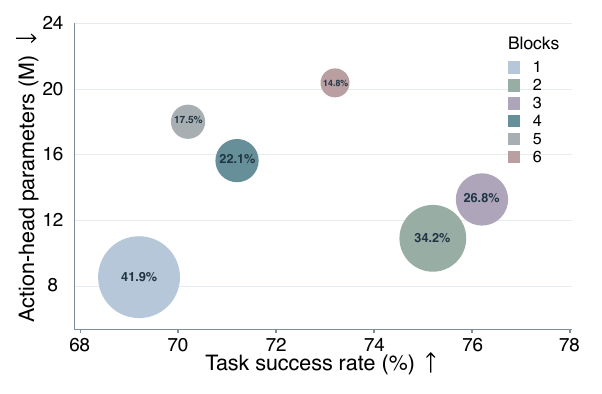}
\caption{\textbf{Comparison of network depth, model size, and task performance on the RoboCasa365 subset.} The horizontal axis shows task success rate and the vertical axis action-head parameter count. Colors distinguish block counts; bubble sizes and the percentages inside indicate final-block spike rates.}
\label{fig:block_depth}
\end{figure}

\mypara{Number of Residual Blocks.}
\label{sec:block_depth}
As shown in Fig.~\ref{fig:block_depth}, increasing network depth from one to two blocks improves task success from 69.2\% to 75.2\%, with parameters rising from 8.54M to 10.90M. A third block yields only a marginal gain (76.2\%) at 13.27M parameters, while deeper networks degrade performance. Meanwhile, spike rates decrease with depth, suggesting excessive suppression of informative features. We therefore adopt two blocks to balance performance and model complexity.

\subsection{Logical Fusion Operators}
\label{sec:logic_gate_ablation}
\begin{table}[!tb]
\centering
\footnotesize
\setlength{\tabcolsep}{1.5pt}
\renewcommand{\arraystretch}{1.12}
\caption{\textbf{Comparison of Different Logical Fusion Strategies for Residual Connections}. ADD produces multi-valued outputs, while the other operations preserve binary outputs.}
\label{tab:act5_logic}
\begin{tabular*}{\columnwidth}{@{\extracolsep{\fill}}llrrrrrr@{}}
\toprule
Merge & Definition & CBL & CSM & NK & OD & TOM & {Avg.} \\
\midrule
ADD & {$S+R$} & 16.0 & 54.0 & 86.0 & 88.0 & 70.0 & 62.8 \\
\midrule
OR & {$S\lor R$} & 28.0 & 58.0 & \textbf{98.0} & 88.0 & 92.0 & 72.8 \\
AND & {$S\land R$} & \textbf{38.0} & 54.0 & 92.0 & 94.0 & 90.0 & 73.6 \\
{Reverse} & {$\neg S\land R$} & 28.0 & 50.0 & 94.0 & \textbf{96.0} & 82.0 & 70.0 \\
{GSR} & {$S\land\neg R$} & {34.0} & {\textbf{60.0}} & {92.0} & {90.0} & {\textbf{100.0}} & {\textbf{75.2}} \\
\bottomrule
\end{tabular*}
\end{table}

\mypara{Quantitative Comparison of Fusion Operators.}
Let $S$ and $R$ denote the shortcut and residual-branch spikes, respectively. We investigate five elementwise residual fusion strategies: addition ($S+R$), conjunction ($S\land R$), disjunction ($S\lor R$), GSR ($S\land\neg R$), and reverse gating ($\neg S\land R$).
% Only addition produces multi-valued outputs, while the remaining operations preserve binary activations. GSR achieves the highest average success rate of 75.2\%, outperforming addition by 12.4\%.
As shown in Tab.~\ref{tab:act5_logic}, logical fusion consistently outperforms addition, demonstrating the benefits of preserving binary activations. Among logical operations, AND surpasses OR, suggesting that selective feature retention is more effective than information accumulation. Building on this, GSR further improves performance through suppressive gating, achieving the highest average success rate of 75.2\%.

\begin{figure}[!tb]
\centering
\includegraphics[width=\columnwidth]{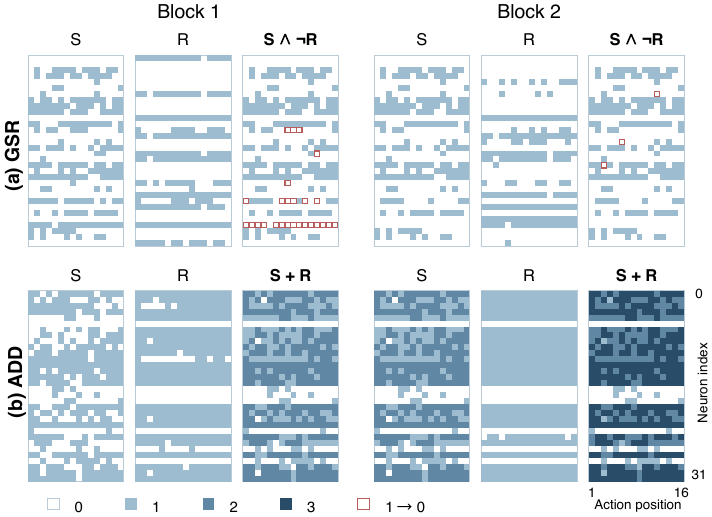}
\caption{\textbf{Spike representations under GSR and ADD.} Each block shows shortcut ($S$), residual ($R$), and output activations. Matrix rows represent 32 neurons and columns 16 action positions. Red outlines mark co-active inputs suppressed to zero by GSR.}
\label{fig:spike_gating_visualization}
\end{figure}

\begin{figure}[!tb]
\centering
\includegraphics[width=\columnwidth]{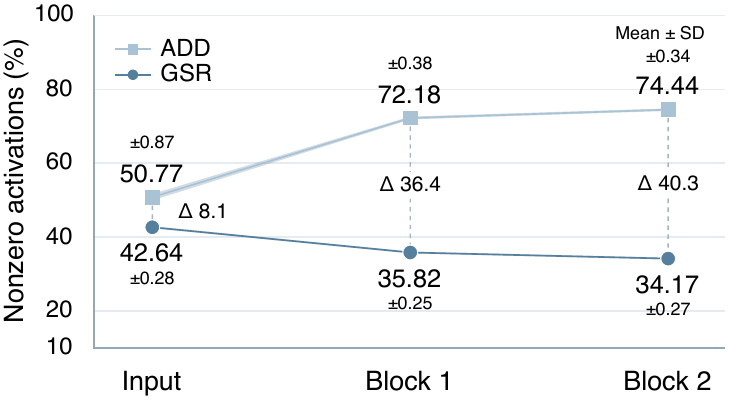}
\caption{\textbf{Activation sparsity across residual blocks.} Lines show mean nonzero activation fractions across 250 episodes. Translucent bands indicate $\pm1$ standard deviation (SD) across episode means, with standard deviations also annotated numerically. $\Delta$ denotes the ADD--GSR gap in percentage points.}
\label{fig:module_activity}
\end{figure}

\mypara{Spike Representations and Sparsity.}
Figure~\ref{fig:spike_gating_visualization} compares the spike representations of GSR and ADD. GSR selectively suppresses shortcut spikes through residual-branch gating while preserving binary outputs, whereas ADD accumulates responses into multi-valued activations. This highlights GSR's effectiveness in binary feature selection.

As shown in Fig.~\ref{fig:module_activity}, GSR reduces nonzero activation rates from 42.64\% to 34.17\% across two blocks, while ADD increases them from 50.77\% to 74.44\%, yielding a 40.27 percentage-point gap. This demonstrates the effectiveness of selective suppression in maintaining sparse activations.
Across 250 episodes, the low standard deviations confirm the consistency of this sparsity advantage. Combined with superior task success, these results demonstrate that GSR enables effective action prediction with sparse activations and reduced computational overhead.

\subsection{Computational Cost and Theoretical Energy}
\label{sec:efficiency}
\begin{table}[!tb]
\centering
\footnotesize
\setlength{\tabcolsep}{2pt}
\renewcommand{\arraystretch}{1.18}
\caption{\textbf{Action-head computational cost.}}
\label{tab:head_parameters}
\begin{tabular*}{\columnwidth}{@{\extracolsep{\fill}}llcr@{}}
\toprule
Generation & Method & Type & Params (M) \\
\midrule
\multirow{2}{*}{\makecell[l]{Direct\\Decoding}}
 & ACT\,\textquoteright{}23 & ANN & 23.022 \\
 & DS-VLA~\cite{lyu2026dsvla}\,\textquoteright{}26 & SNN & 17.738 \\
\midrule
\multirow{3}{*}{\makecell[l]{Flow\\Matching}}
 & $\pi_0$\,\textquoteright{}25 & ANN & 314.713 \\
 & $\pi_{0.5}$\,\textquoteright{}25 & ANN & 430.098 \\
 & \textbf{SpikeFlowVLA (Ours)} & SNN & \textbf{10.901} \\
\bottomrule
\end{tabular*}
\end{table}

\mypara{Computational cost.}
We compare the parameter counts of action-generation modules across methods, as shown in Table~\ref{tab:head_parameters}. Owing to our shallow architecture design, SpikeFlowVLA's flow-matching action head contains approximately 10.901M parameters under the RoboCasa365 configuration, making it substantially more compact than the large action experts in $\pi_0$ (314.713M) and $\pi_{0.5}$ (430.098M), as well as direct-decoding baselines such as ACT (23.022M) and DS-VLA (17.738M).

\mypara{Theoretical Arithmetic Energy of GSR.}
We estimate theoretical arithmetic energy using spike events from real-observation replay on the RoboCasa365 subset and standard 45\,nm CMOS operation costs~\cite{horowitz2014computing}. We compare GSR with two iso-architectural baselines: a continuous-valued network using dense MAC operations and an additive residual variant with multi-valued activations. GSR achieves an energy cost of only 0.169\,mJ per action chunk, reducing energy consumption by 95.15\% and 69.57\% compared with the continuous-valued (3.473\,mJ) and additive residual (0.554\,mJ) baselines, respectively. These improvements stem from sparse, binary event-driven accumulation, which avoids dense MAC operations and multi-valued overhead.
\section{{Conclusion}}
\label{sec:conclusion}

We presented SpikeFlowVLA, a lightweight binary-spiking flow-matching framework for efficient robotic action generation. Its shallow two-block velocity predictor incorporates GSR modules to preserve binary activations and enable selective feature suppression, reducing computational overhead and promoting sparse representations. Extensive experiments on LIBERO, RoboCasa365, and real-world humanoid tasks demonstrate competitive or superior performance compared with continuous-valued and existing spiking VLA methods. Furthermore, parameter comparisons and spike-based arithmetic energy estimates confirm substantial efficiency gains, highlighting the potential of binary spiking networks for energy-efficient robotic control.
%
% \section*{LLM Usage Statement}
% We used OpenAI's GPT to assist with editing and refining author-developed content, including manuscript text, related-work discussions, experimental procedures and analyses and figures. GPT also provided reviewer-style feedback on the manuscript. This tool was used under the authors' supervision. No LLMs or generative AI tools were used to create data, generate synthetic data, or annotate data. The authors reviewed and verified the resulting content and take full responsibility for the entire submission.

{
    \small
    \bibliographystyle{ieeenat_fullname}
    \bibliography{main}
}

\clearpage
\maketitlesupplementary
\appendix
\renewcommand{\thesubsection}{\thesection.\arabic{subsection}}

\addtocontents{toc}{\protect\setcounter{tocdepth}{3}}
{
\hypersetup{linktoc=all,linkcolor=black}
\section*{\contentsname}
\makeatletter
\@starttoc{toc}
\makeatother
}

\section{More Details of SpikeFlowVLA}

\subsection{Details of Multimodal Condition Encoding}
\label{supp:cond_enc}
To supplement Sec.~3.1 of the main paper, this section details the architecture and mathematical formulation of the Multimodal Condition Encoding module, which leverages heterogeneous inputs to construct a compact condition representation $\mathbf{c}_k$ encoding multimodal (vision-language and state) information for the spiking velocity predictor.

Following NeuroVLA~\cite{guo2026brain}, it processes two input streams at action step $k$. (i) \emph{Vision-language encoding and fusion.} A pretrained VLM jointly encodes the multi-camera RGB observations and the language instruction, and a Q-Former~\cite{li2023blip} compresses the VLM output into a fixed number of action-relevant semantic tokens. (ii) \emph{Proprioceptive state encoding.} A GRU~\cite{cho2014learning} encodes the recent history of robot states into a dynamic state embedding, which modulates the semantic tokens through gated FiLM~\cite{perez2018film}. The encoder runs once per action chunk, and $\mathbf{c}_k$ is reused across all $K$ Euler steps of the flow-matching head, which numerically integrate the learned velocity field to progressively transform Gaussian noise into an action chunk.

\subsubsection{Visual and Text Features}
This module extracts dense multimodal representations from the multi-view visual observations and language instruction, and compresses them into a compact set of action-relevant semantic tokens $\mathbf{z}_k$.

\mypara{Input construction.}
At action step $k$, the encoder receives $N_c$ RGB frames $\{V_k^i\}_{i=1}^{N_c}$, one per camera, together with the task instruction $I$. We use $N_c{=}2$ on LIBERO (third-person and wrist views), $N_c{=}3$ on the RoboCasa365 subset (left, right, and wrist views), and $N_c{=}3$ on the humanoid robot (head, left-wrist, and right-wrist views). Each frame is resized to $224\times 224$ and tokenized by the native vision encoder of the VLM.
Following the benchmark-specific backbone configurations of NeuroVLA~\cite{guo2026brain}, we use Qwen2.5-VL-3B-Instruct~\cite{bai2025qwen25vl} on LIBERO and Qwen3-VL-4B-Instruct~\cite{bai2025qwen3vl} on the other benchmarks.
The VLM $\mathcal{E}$ serves as a feature extractor that encodes the visual and instruction tokens in a single forward pass:
\begin{equation}
\mathbf{h}_k=\mathcal{E}\big(\{V_k^i\}_{i=1}^{N_c},\, I;\, \theta_{\mathcal{E}}\big),
\label{eq:vlm}
\end{equation}
where $\mathbf{h}_k=\{\mathbf{h}_k^{(1)},\dots,\mathbf{h}_k^{(L_v)}\}$ is the stack of hidden states from all $L_v$ transformer layers, $\mathbf{h}_k^{(l)}$ is the output of the $l$-th layer over the visual and instruction tokens, and $\theta_{\mathcal{E}}$ denotes the VLM parameters.

\mypara{Layer-wise Q-Former.}
Dense VLM features contain many visual and text tokens with high-dimensional representations. To reduce the feature complexity passed to subsequent modules, we use a Q-Former~\cite{li2023blip} $\mathcal{Q}$ to aggregate these features into a compact, fixed-length representation, providing a consistent interface for downstream condition construction.

Specifically, $\mathcal{Q}$ uses $N_q$ learnable query tokens
$\mathbf{q}\in\mathbb{R}^{N_q\times D_q}$ and reads the hidden states
from a range of VLM layers $[l_{\text{start}}, l_{\text{end}}]$,
as in NeuroVLA.
The selected features are linearly projected to $D_q=768$ dimensions
and processed by $\mathcal{Q}$:
\begin{equation}
\mathbf{z}_k
=
\mathcal{Q}\big(
\{\mathbf{h}_k^{(l)}\}_{l=l_{\text{start}}}^{l_{\text{end}}},\,\mathbf{q};\,
\theta_{\mathcal{Q}}
\big)
\in\mathbb{R}^{N_q\times D_q},
\label{eq:qformer}
\end{equation}
where $\theta_{\mathcal{Q}}$ denotes the Q-Former parameters,
including the input projection.
We use $N_q=8$ for LIBERO and $N_q=16$ for both the RoboCasa365
subset and the humanoid robot.

As a result, $\mathbf{z}_k$ provides a task-relevant semantic
summary of the current visual scene and instruction.
By aggregating visual and textual information while reducing both the token count and feature dimension, the Q-Former produces a compact, fixed-length semantic representation that facilitates subsequent fusion with proprioceptive history.

\subsubsection{Action Features}
To incorporate physical motion cues, this module encodes the robot's recent proprioceptive history into a temporal state embedding $\mathbf{m}_k$ and uses it to modulate the semantic tokens $\mathbf{z}_k$ into the final condition $\mathbf{c}_k$.

\mypara{Temporal state encoding with GRU.}
Proprioceptive history provides temporal context beyond the current robot configuration, helping inform subsequent action prediction.
We therefore employ a GRU~\cite{cho2014learning} to use information from past proprioceptive states to guide subsequent action prediction.
Its gated recurrent structure selectively retains relevant historical information while incorporating new state observations. Compared with an LSTM~\cite{hochreiter1997long}, a GRU uses fewer gates and parameters at matched dimensions, providing lightweight temporal memory for action generation.

Let $\mathbf{s}_{k-M+1:k}\in\mathbb{R}^{M\times D}$ denote the proprioceptive states over the recent $M$ action steps, where each state $\mathbf{s}_k\in\mathbb{R}^{D}$ contains information such as joint angles and gripper opening.
The GRU processes this sequence step by step, and its final hidden state serves as a compact state embedding $\mathbf{m}_k$:
\begin{equation}
\mathbf{m}_k=\mathrm{GRU}\big(\mathbf{s}_{k-M+1:k};\,\theta_{\mathrm{GRU}}\big)\in\mathbb{R}^{D_m},
\label{eq:gru}
\end{equation}
where $\theta_{\mathrm{GRU}}$ denotes the GRU parameters and $D_m$ is the embedding dimension.
The resulting embedding summarizes recent changes in the robot's configuration, complementing the visual and textual representation with temporal motion context for subsequent action prediction.

\mypara{Gated FiLM.}
To incorporate proprioceptive history into task semantics for action prediction, we fuse the state embedding $\mathbf{m}_k$ with the semantic feature $\mathbf{z}_k$ from Eq.~\eqref{eq:qformer} using a gated FiLM~\cite{perez2018film}.

First, we compute a state-conditioned gate \(\mathbf{g}_k\) to adaptively regulate the contribution of the semantic features:
\begin{equation}
\mathbf{g}_k=\sigma\big(\mathcal{F}_g(\mathbf{m}_k)\big),
\label{eq:gate}
\end{equation}
where $\sigma(\cdot)$ is the sigmoid function and $\mathcal{F}_g$ is a linear mapping.
The gate controls how much of the semantic feature passes through.
Then, $\mathbf{m}_k$ is mapped to a scale $\boldsymbol{\gamma}_k$ and a shift $\boldsymbol{\beta}_k$, which modulate the gated semantic feature to produce the condition $\mathbf{c}_k$:
\begin{equation}
\boldsymbol{\gamma}_k=\mathcal{F}_{\gamma}(\mathbf{m}_k),\quad
\boldsymbol{\beta}_k=\mathcal{F}_{\beta}(\mathbf{m}_k),
\label{eq:film_param}
\end{equation}
\begin{equation}
\mathbf{c}_k=(1+\boldsymbol{\gamma}_k)\cdot(\mathbf{g}_k\cdot\mathbf{z}_k)+\boldsymbol{\beta}_k,
\label{eq:film}
\end{equation}
where $\mathcal{F}_{\gamma}$ and $\mathcal{F}_{\beta}$ are the corresponding linear mappings and $\cdot$ denotes the element-wise product.
Together, Eqs.~\eqref{eq:gru}--\eqref{eq:film} give the full form of $\mathbf{c}_k=\mathrm{FiLM}(\mathbf{z}_k,\mathrm{GRU}(\mathbf{s}_{k-M+1:k}))$ in the main paper.

Finally, the resulting condition $\mathbf{c}_k$ combines task semantics with proprioceptive history and is reused across all $K$ Euler steps, providing compact and consistent multimodal guidance for action generation.

\subsection{Details of Lightweight Spiking Flow Matching}
Algorithm~\ref{alg:sfm} summarizes the training and inference procedures of Lightweight Spiking Flow Matching. Equation references within the algorithm refer to the main paper.

\mypara{Training.}
% For each sample, given the condition $\mathbf{c}_k$, the ground-truth action chunk serves as the data
% destination $\mathbf{x}_1=\mathbf{a}_{k+1:k+N}$. We sample the noise
% starting point $\mathbf{x}_0=\boldsymbol{\epsilon}$ and the flow time
% $t$, construct the intermediate action chunk $\mathbf{x}_t$, and train
% $v_\theta$ to regress the target velocity $\mathbf{x}_1-\mathbf{x}_0$.
We independently sample a noise starting point $\mathbf{x}_0=\boldsymbol{\epsilon}$, whose entries follow a standard normal distribution, and a flow time $t\sim\mathcal{U}(0,1)$. The noise has the same shape as $\mathbf{x}_1\in\mathbb{R}^{N\times D}$, and a single $t$ is shared across all action positions within each sample. The intermediate action chunk and its target velocity are
\begin{equation}
\begin{aligned}
\mathbf{x}_t &= (1-t)\mathbf{x}_0+t\mathbf{x}_1,\\
\frac{\mathrm{d}\mathbf{x}_t}{\mathrm{d}t} &= \mathbf{x}_1-\mathbf{x}_0.
\end{aligned}
\end{equation}
Thus, $t=0$ corresponds to the noise endpoint and $t=1$ to the demonstrated action chunk. For a fixed pair of endpoints, the target velocity is constant along this interpolation path. The spiking velocity predictor takes $(\mathbf{x}_t,\mathbf{c}_k,t)$ as input and outputs a continuous velocity tensor in $\mathbb{R}^{N\times D}$. Following Eq.~(3) of the main paper, it is optimized using the flow-matching objective
\begin{equation}
\mathcal{L}_{\mathrm{FM}}(\theta)=\mathbb{E}_{\mathbf{x}_0,\mathbf{x}_1,t,\mathbf{c}_k}\left[\left\|\mathbf{v}_\theta(\mathbf{x}_t,\mathbf{c}_k,t)-(\mathbf{x}_1-\mathbf{x}_0)\right\|_F^2\right].
\end{equation}
Here, $\mathbf{x}_1$ and $\mathbf{c}_k$ are obtained from the same demonstration sample. The squared Frobenius norm aggregates prediction errors over all $N$ action positions and $D$ action dimensions.

\mypara{Inference.}
% At action step $k$, $\mathbf{c}_k$ is computed once from the current observations. Starting from $\mathbf{x}_0\sim\mathcal{N}(\mathbf{0}, \mathbf{I})$, we perform $K$ Euler steps with $\Delta t=1/K$ and take the resulting $\mathbf{x}_1$ as the predicted action chunk $\hat{\mathbf{a}}_{k+1:k+N}$. The robot executes the first $N_e$ actions and then replans.
At each Euler step, the predictor estimates velocities for all $N$ action positions in parallel in a single forward pass, and the entire action chunk is updated simultaneously:
\begin{equation}
\mathbf{x}_{t+\Delta t}=\mathbf{x}_t+\Delta t\,\mathbf{v}_\theta(\mathbf{x}_t,\mathbf{c}_k,t).
\end{equation}
The condition $\mathbf{c}_k$ remains fixed throughout the $K$ Euler steps. Although the spiking backbone maintains binary representations between GSR blocks, its output velocity and the evolving action chunk remain continuous.

\begin{algorithm}[t]
\caption{Lightweight Spiking Flow Matching}
\label{alg:sfm}
\begin{algorithmic}[1]
\Require Dataset $\mathcal{D}$; Euler steps $K$; action chunk length $N$;
         execution horizon $N_e$
\Statex
\Statex \textbf{Spiking velocity predictor}
\Function{$v_\theta$}{$\mathbf{x}_t, \mathbf{c}, t$}
  \State $\mathbf{x}'_t \gets \mathcal{F}_x(\mathbf{x}_t) + \mathcal{F}_c(\mathbf{c})
         + \mathcal{F}_t(\phi(t)) + \mathbf{p}$
         \Comment{Eq.~(4)}
  \State $\tilde{\mathbf{x}}_t \gets \mathcal{B}(\mathbf{x}'_t)$
         \Comment{LIF, Eq.~(5)}
  \For{$l = 1, 2$}
    \State $\tilde{\mathbf{x}}_t \gets \tilde{\mathbf{x}}_t \odot
           \big[\ominus\,\mathcal{B}(\mathbf{w}_l\tilde{\mathbf{x}}_t + \mathbf{b}_l)\big]$
           \Comment{GSR, Eq.~(6)--(7)}
  \EndFor
  \State $\mathbf{v}_t \gets \mathbf{w}_{\mathrm{out}}\,
         \mathrm{LayerNorm}(\tilde{\mathbf{x}}_t) + \mathbf{b}_{\mathrm{out}}$
  \State \Return $\mathbf{v}_t$
\EndFunction
\Statex
\Statex \textbf{Training}
\Repeat
  \State Sample $(\{V^i_k\}_{i=1}^{N_c}, I, \mathbf{s}_{k-M+1:k},
         \mathbf{a}_{k+1:k+N}) \sim \mathcal{D}$
  \State $\mathbf{c}_k \gets \mathrm{FiLM}\big(\mathbf{z}_k,
         \mathrm{GRU}(\mathbf{s}_{k-M+1:k})\big)$,\;
         $\mathbf{z}_k = \mathcal{Q}\big(\mathcal{E}(\{V^i_k\}_{i=1}^{N_c}, I)\big)$
         \Comment{Eq.~(1)--(2)}
  \State $\mathbf{x}_1 \gets \mathbf{a}_{k+1:k+N}$,\;
         $\mathbf{x}_0 \gets \boldsymbol{\epsilon}$,\;
         $\boldsymbol{\epsilon} \sim \mathcal{N}(\mathbf{0},\mathbf{I})$,\;
         $t \sim \mathcal{U}(0,1)$
  \State $\mathbf{x}_t \gets (1-t)\,\mathbf{x}_0 + t\,\mathbf{x}_1$
  \State $\mathcal{L}_{\mathrm{FM}}(\theta) \gets
         \big\| v_\theta(\mathbf{x}_t, \mathbf{c}_k, t)
         - (\mathbf{x}_1 - \mathbf{x}_0) \big\|_F^2$
         \Comment{Eq.~(3)}
  \State Update $\theta$
\Until{converged}
\Statex
\Statex \textbf{Inference}
\While{task not finished}
  \State Observe $\{V^i_k\}_{i=1}^{N_c}, I, \mathbf{s}_{k-M+1:k}$;
         compute $\mathbf{c}_k$ by Eq.~(1)--(2)
  \State $\mathbf{x}_0 \sim \mathcal{N}(\mathbf{0},\mathbf{I})$,\;
         $\Delta t \gets 1/K$
  \For{$t = 0, \Delta t, \dots, 1-\Delta t$}
    \State $\mathbf{x}_{t+\Delta t} \gets \mathbf{x}_t + \Delta t\,
           v_\theta(\mathbf{x}_t, \mathbf{c}_k, t)$
  \EndFor
  \State $\hat{\mathbf{a}}_{k+1:k+N} \gets \mathbf{x}_1$
  \State Execute $\hat{\mathbf{a}}_{k+1:k+N_e}$;\; $k \gets k + N_e$
\EndWhile
\end{algorithmic}
\end{algorithm}

\subsection{Details of Binary Velocity Predictor}
% The binary velocity predictor learns a conditional velocity field through flow matching and generates an action chunk by iteratively transforming Gaussian noise into continuous actions using Euler integration. At each integration step, it takes the noisy action chunk, flow time, and multimodal condition as inputs and maps their fused representations to binary spikes through an LIF operation. These spikes pass through two GSR blocks with a hidden dimension of 1536 before output normalization and a linear readout produce continuous velocity predictions for all action positions in parallel. The predicted velocity updates the action chunk at each Euler step. The binary constraint applies to the intermediate spike representations, while the predicted velocity and action chunk remain continuous. Neuron states are reset at each velocity evaluation, and the multimodal condition is computed once per action chunk and reused across all $K$ Euler integration steps.
The binary velocity predictor learns a conditional velocity field through flow matching and generates an action chunk by iteratively transforming Gaussian noise into continuous actions using Euler integration.
At each Euler step, it takes the noisy action chunk $\mathbf{x}_t$, flow time $t$, and multimodal condition $\mathbf{c}$ as inputs and maps their fused representations to binary spikes through an LIF operation.
These spikes pass through two GSR blocks with a hidden dimension of 1536 before output normalization and a linear readout produce continuous velocity predictions for all action positions in parallel. The predicted velocity updates the action chunk at each Euler step.

The binary constraint applies to the intermediate spike representations, while the predicted velocity and action chunk remain continuous. The multimodal condition is computed once per action chunk and reused across all $K$ Euler steps.

\subsection{Details of Gated Suppressive Residual}
% 通过脉冲的方式降低功耗一方面是因为计算上将浮点数相乘变成相加，另一方面脉冲会选择性减少计算次数，同时纯01脉冲也会相对于多幅值的脉冲降低能耗。为了将连续值计算变为事件计算，我们设计了严格01脉冲方式，同时为了也尽可能的降低脉冲率，我们通过抑制门控的方式来降低脉冲率，以此来保留更多最有效的信息。
% 然后就是第三个模块儿，就是你的残差抑制，你为什么从要保留？
% 要保留更多的信息，变成了抑制或者说采样率必定下降。因为这个明显是删除掉了更多的信息，那中间这个转折，你就要去想怎么写。
Spiking computation, including both binary and multi-valued spike representations, can reduce arithmetic energy in two ways. First, spike-driven weighted accumulation can replace floating-point multiplications with event-triggered additions, with integer-valued spike amplitudes represented by repeated unit-event accumulations. Second, sparse spike activity reduces the number of required accumulations by skipping inactive inputs. 
We therefore design a strictly binary spiking residual module within the action head that reduces spike activity through gated suppression to generate actions while further avoiding the repeated accumulations or magnitude-dependent operations associated with multi-valued activations.

GSR applies logical NOT and AND operations to the residual and shortcut branches:
\begin{equation}
\mathcal G(\tilde{\mathbf x}_t)
=\tilde{\mathbf x}_t\odot
\left[{\ominus\,}\mathcal B\!\left({\mathbf w}\tilde{\mathbf x}_t+\mathbf b\right)\right].
\end{equation}
% Here, $\mathbf w$ and $\mathbf b$ denote the residual branch's weight matrix and bias, $\mathcal B$ denotes the LIF operation~\cite{maass1997networks}, $\ominus$ denotes elementwise logical negation, and $\odot$ denotes logical AND.
Here, $\mathbf{w}$ and $\mathbf{b}$ denote the residual branch's weight matrix and bias, $\mathcal{B}$ denotes the LIF operation~\cite{maass1997networks} defined in Eq.~(5) of the main paper, $\ominus$ denotes element-wise logical negation, and $\odot$ denotes logical AND.

The residual branch acts as a suppressive gate. A residual spike suppresses the corresponding shortcut spike, while no residual spike allows it to pass. For example, given shortcut spikes $[0,1,1,0]$ and residual spikes $[0,1,0,1]$, negating the residual gives $[1,0,1,0]$. Applying logical AND with the shortcut then produces $[0,0,1,0]$. The second shortcut spike is suppressed, while the third is retained. Thus, GSR keeps the output strictly binary and selectively suppresses shortcut spikes without introducing spikes at previously inactive positions.

GSR therefore uses the negated residual-branch output as a suppressive gate to reduce spike activity while selectively retaining useful information from the shortcut branch. Shortcut spikes are preserved where the residual branch is inactive and suppressed where it produces spikes. Consequently, the output activation rate is lower than or equal to that of the shortcut input, with the reduction determined by the overlap between shortcut and residual spikes. Unlike additive fusion, GSR preserves binary activation magnitudes while learning which shortcut events should propagate to subsequent blocks.

The gating mechanism is optimized jointly with the action-generation objective, allowing suppression to adapt to the information needed for action prediction. This design aims to preserve useful shortcut features while reducing unnecessary spike transmission. The resulting sparse binary outputs reduce the number of event-driven accumulations required by subsequent linear layers, providing a structural basis for energy-efficient action generation.

\section{More Experiments}

\subsection{More Implementation Details}

\mypara{LIBERO.}
We use the LIBERO-Spatial, Object, Goal, and Long suites, comprising 40 tasks~\cite{liu2023libero}. Inputs include external and wrist-view images, a language instruction, and robot-state history. The policy predicts seven-dimensional actions for eight future steps.

\mypara{RoboCasa365 subset.}
We select five tasks from RoboCasa365~\cite{nasiriany2026robocasa365} to form the evaluation subset: CloseBlenderLid (CBL), \allowbreak CoffeeSetupMug (CSM), \allowbreak NavigateKitchen (NK), \allowbreak OpenDrawer (OD), and TurnOnMicrowave (TOM). These tasks cover lid closing, mug placement, navigation, drawer manipulation, and button interaction, enabling evaluation across different action patterns. Inputs include left and right external views, a wrist view, a language instruction, and robot-state history. The policy predicts 12-dimensional actions for 16 future steps.

\mypara{Real-world experiments.}
We evaluate SpikeFlowVLA on a {humanoid robot} across four tasks, including bowl stacking, can placement, barcode scanning, and {inter-arm object handover followed by placement at a designated location}. The policy receives language instructions, images from a head camera and two wrist cameras, and the latest eight robot states. It predicts 16-step action chunks for both arms and grippers, executes the first eight steps, and then replans. The target action-command frequency is 10 Hz.

\mypara{Baselines.}
We compare SpikeFlowVLA with continuous-valued action-generation methods and existing spiking VLA models. The continuous-valued baselines include ACT~\cite{zhao2023act}, $\pi_0$~\cite{black2024pi_0}, $\pi_{0.5}$~\cite{black2025pi}, and Qwen-GR00T~\cite{starvla2026codebase}. ACT represents Transformer-based action-chunk prediction, providing a reference for generating multiple future actions without iterative flow integration. In contrast, $\pi_0$, $\pi_{0.5}$, and Qwen-GR00T generate continuous action chunks through flow matching. We include these methods to examine whether a lightweight binary-spiking velocity predictor can maintain competitive task performance relative to continuous-valued action-generation architectures.

The spiking baselines include NeuroVLA~\cite{guo2026brain}, Spike-driven VLA~\cite{wang2026spike}, and DS-VLA~\cite{lyu2026dsvla}. NeuroVLA uses a spiking residual action head and provides a closely related reference for our spiking action-generation design. Spike-driven VLA employs a spiking Transformer for action prediction, while DS-VLA incorporates dendritic spiking dynamics and inhibitory gating. These methods cover different approaches to incorporating spiking computation into VLA models, allowing us to compare our binary-spiking flow-matching head with existing spiking action predictors.

From the perspective of action generation, ACT~\cite{zhao2023act} and Spike-driven VLA~\cite{wang2026spike} directly predict continuous action chunks using Transformer-based decoders, while NeuroVLA~\cite{guo2026brain} and DS-VLA~\cite{lyu2026dsvla} decode continuous actions from spiking neuronal states. These methods perform direct action prediction rather than iterative diffusion or flow-based sampling. In contrast, $\pi_0$~\cite{black2024pi_0}, $\pi_{0.5}$~\cite{black2025pi}, and Qwen-GR00T~\cite{starvla2026codebase} use flow matching to model conditional action distributions by transporting noise into action chunks. This formulation supports diverse action trajectories and parallel updates across action positions, but requires repeated velocity evaluations. SpikeFlowVLA retains this generative formulation while using a lightweight binary-spiking velocity predictor to reduce its arithmetic cost.

On LIBERO, we compare with all seven baselines listed above. On the RoboCasa365 subset, we compare with ACT, $\pi_0$, Qwen-GR00T, and NeuroVLA, covering action-chunk prediction, continuous-valued flow matching, and spiking action prediction. For the real-world experiments, we use $\pi_{0.5}$ as a strong continuous-valued flow-matching baseline to assess the effectiveness of our method under physical sensing and execution conditions.

\mypara{Implementation details.}
LIBERO uses Qwen2.5-VL-3B-Instruct~\cite{bai2025qwen25vl}, while the RoboCasa365 subset and real-world experiments use Qwen3-VL-4B-Instruct~\cite{bai2025qwen3vl}, with 8, 16, and 16 Q-Former queries, respectively. Across these three settings, the number of cameras $N_c$ is 2, 3, and 3, the state-history length $M$ is 16, 16, and 8, and the predicted action-chunk length $N$ is 8, 16, and 16, respectively. The spiking velocity predictor has hidden dimension 1536 and two logic residual blocks, and performs $K=10$ Euler steps. The models are trained for 50,000, 70,000, and 30,000 steps, respectively.

\mypara{Evaluation protocol.}
We evaluate simulation tasks with a fixed random seed, using 50 episodes per task, totaling 2,000 and 250 episodes per round for LIBERO and the RoboCasa365 subset, respectively, and report average task success rates. Real-world evaluation covers barcode scanning, object handover followed by placement, bowl stacking, and placing an object beside a pot. We conduct 10 trials per task, totaling 40 trials, and report per-task success rates and the average across the four tasks.

\subsection{More Experiment Results}
\label{sec:more_experiment_results}

% We provide additional ablations on the core components on LIBERO, the number of flow-matching integration steps, and the number of spiking simulation steps.
% 实验部分要补充分析

\subsubsection{Component Ablation on the RoboCasa365 Subset}
% Table~\ref{tab:supp_robocasa_component_energy} summarizes average task success and the estimated arithmetic energy of the two residual-blocks for the core component ablations. SpikeFlowVLA achieves an average success rate of 75.2\%, compared with 70.8\% for the continuous-valued residual MLP (w/o Spiking), while reducing estimated arithmetic energy from 3.473 to 0.169\,mJ per action chunk. This corresponds to a 4.4\% absolute improvement in success rate and a 95.15\% reduction in arithmetic energy. Compared with the spiking predictor without gated suppressive residual connections (w/o GSR), the full model improves average success from 49.2\% to 75.2\%, an absolute gain of 26.0\%, while gated suppressive residual connections further reduce spike activity while preserving binary representations, with estimated arithmetic energy decreasing from 0.208 to 0.169\,mJ per action chunk. These results suggest that binary computation alone is insufficient for effective action generation and that GSR, by preserving useful information through residual modules and maintaining binary transmission through suppressive gating, contributes to task performance while supporting sparse event-driven computation.
Tab.~\ref{tab:supp_robocasa_component_energy} summarizes average task success and the estimated arithmetic energy of the two residual-blocks for the core component ablations on the RoboCasa365 subset.
SpikeFlowVLA achieves an average success rate of 75.2\%, compared with 70.8\% for the continuous-valued residual MLP (w/o Spiking), while reducing estimated arithmetic energy from 3.473 to 0.169\,mJ per action chunk. This corresponds to a 4.4\% absolute improvement in success rate and a 95.15\% reduction in arithmetic energy.

Compared with the spiking predictor without gated suppressive residual connections (w/o GSR), the full model improves average success from 49.2\% to 75.2\%, an absolute gain of 26.0\%, while gated suppressive residual connections further reduce spike activity while preserving binary representations, with estimated arithmetic energy decreasing from 0.208 to 0.169\,mJ per action chunk.

These results suggest that binary computation alone is insufficient for effective action generation and that GSR, by preserving useful information through residual modules and maintaining binary transmission through suppressive gating, contributes to task performance while supporting sparse event-driven computation.

\begin{table}[t]
\centering
\footnotesize
\setlength{\tabcolsep}{1.5pt}
\renewcommand{\arraystretch}{1.12}
\caption{\textbf{Task performance and arithmetic energy of core component ablations on the RoboCasa365 subset.} Avg. success denotes the mean success rate across the five tasks. Energy denotes the estimated arithmetic energy of the two residual blocks, measured in mJ per action chunk.}
\label{tab:supp_robocasa_component_energy}
\begin{tabular*}{\columnwidth}{@{\extracolsep{\fill}}lrr@{}}
\toprule
Module & Avg. success (\%) & Energy (mJ/chunk) \\
\midrule
w/o Spiking & 70.8 & 3.473 \\
w/o GSR & 49.2 & 0.208 \\
\textbf{SpikeFlowVLA (Ours)} & \textbf{75.2} & \textbf{0.169} \\
\bottomrule
\end{tabular*}
\end{table}

\mypara{Energy accounting.}
We use 4.6\,pJ per MAC and 0.9\,pJ per AC~\cite{horowitz2014computing}. The continuous-valued baseline is counted from dense operations. The energy estimates for the two residual blocks are averaged over the test set.
We also report the estimated synaptic arithmetic energy of the action head as 2.9179\,mJ per action chunk on the RoboCasa365 subset and 1.5437\,mJ on LIBERO, with $T_s=1$ and $K=10$. The higher energy on RoboCasa365 primarily stems from its longer action chunks (16 vs. 8 action positions).

\subsubsection{Component Ablation on LIBERO}
Tab.~\ref{tab:supp_libero_ablation} evaluates the contributions of binary spiking and GSR on LIBERO. SpikeFlowVLA achieves the highest average success rate of 97.20\%, exceeding the continuous-valued residual MLP (w/o Spiking) by 0.55\% in absolute success rate. This result suggests that binary spiking can reduce arithmetic energy while preserving and selectively transmitting information useful for action generation. Compared with the spiking predictor without gated suppressive residual connections (w/o GSR), the full model improves average success from 95.10\% to 97.20\%, an absolute gain of 2.10\%. The largest improvement occurs on Long, where success increases from 87.80\% to 93.40\%. Although both the full model and w/o GSR maintain binary transmission, these results suggest that GSR enables more effective information transmission through selective spike suppression, thereby improving task performance while preserving binary representations.

\begin{table}[t]
\centering
\footnotesize
\setlength{\tabcolsep}{1.5pt}
\renewcommand{\arraystretch}{1.12}
\caption{\textbf{Core component ablation on LIBERO.} Values are success rates (\%). Avg. denotes the mean across the four suites.}
\label{tab:supp_libero_ablation}
\begin{tabular*}{\columnwidth}{@{\extracolsep{\fill}}lrrrrr@{}}
\toprule
Module & Spatial & Object & Goal & Long & Avg. \\
\midrule
w/o Spiking & 97.00 & \textbf{99.40} & 98.20 & 92.00 & 96.65 \\
w/o GSR & 97.20 & 99.20 & 96.20 & 87.80 & 95.10 \\
\textbf{SpikeFlowVLA (Ours)} & \textbf{97.80} & 99.20 & \textbf{98.40} & \textbf{93.40} & \textbf{97.20} \\
\bottomrule
\end{tabular*}
\end{table}

% \begin{table}[t]
% \centering
% \footnotesize
% \setlength{\tabcolsep}{1.5pt}
% \renewcommand{\arraystretch}{1.12}
% \caption{\textbf{Ablation of flow-matching integration steps on the RoboCasa365 subset.} $K$ denotes the number of Euler steps at inference time. Values are success rates (\%).}
% \label{tab:supp_integration_steps}
% \begin{tabular*}{\columnwidth}{@{\extracolsep{\fill}}lrrrrrr@{}}
% \toprule
% Steps $K$ & CBL & CSM & NK & OD & TOM & Avg. \\
% \midrule
% 5 & 32.0 & 70.0 & 90.0 & 88.0 & 88.0 & 73.6 \\
% 6 & 36.0 & 72.0 & 92.0 & 92.0 & 90.0 & 76.4 \\
% 7 & 20.0 & 66.0 & 92.0 & 96.0 & 90.0 & 72.8 \\
% 8 & 42.0 & 66.0 & 92.0 & 94.0 & 90.0 & 76.8 \\
% 9 & 30.0 & 76.0 & 88.0 & 94.0 & 92.0 & 76.0 \\
% 10 & 34.0 & 64.0 & 92.0 & 98.0 & 88.0 & 75.2 \\
% 11 & 30.0 & 70.0 & 98.0 & 90.0 & 88.0 & 75.2 \\
% 12 & 26.0 & 68.0 & 96.0 & 86.0 & 88.0 & 72.8 \\
% 13 & 20.0 & 74.0 & 94.0 & 94.0 & 94.0 & 75.2 \\
% 14 & 24.0 & 66.0 & 96.0 & 88.0 & 90.0 & 72.8 \\
% 15 & 32.0 & 64.0 & 88.0 & 92.0 & 92.0 & 73.6 \\
% \bottomrule
% \end{tabular*}
% \end{table}

\begin{table}[t]
\centering
\footnotesize
\setlength{\tabcolsep}{1.5pt}
\renewcommand{\arraystretch}{1.12}
\caption{\textbf{Ablation of flow-matching Euler steps on the RoboCasa365 subset.} $K$ denotes the number of Euler steps at inference time. Values are success rates (\%).}
\label{tab:supp_integration_steps}
\begin{tabular*}{\columnwidth}{@{\extracolsep{\fill}}lrrrrrr@{}}
\toprule
Steps $K$ & CBL & CSM & NK & OD & TOM & Avg. \\
\midrule
5 & 32.0 & \textbf{70.0} & 90.0 & 88.0 & 88.0 & 73.6 \\
10 & \textbf{34.0} & 60.0 & \textbf{92.0} & 90.0 & \textbf{100.0} & \textbf{75.2} \\
15 & 32.0 & 64.0 & 88.0 & \textbf{92.0} & 92.0 & 73.6 \\
\bottomrule
\end{tabular*}
\end{table}

\begin{table}[t]
\centering
\footnotesize
\setlength{\tabcolsep}{1pt}
\renewcommand{\arraystretch}{1.12}
\caption{\textbf{Ablation of spiking simulation steps on LIBERO.} Values are success rates (\%) over 500 episodes per suite, with $K=10$. Energy denotes the estimated synaptic arithmetic energy of the two residual blocks (mJ per action chunk).}
\label{tab:supp_libero_spiking_steps}
\begin{tabular*}{\columnwidth}{@{\extracolsep{\fill}}lrrrrrr@{}}
\toprule
Steps $T_s$ & Spatial & Object & Goal & Long & Avg. & Energy \\
\midrule
1 & 97.80 & 99.20 & 98.40 & 93.40 & 97.20 & \textbf{0.1159} \\
2 & \textbf{99.20} & 99.20 & 97.80 & 92.60 & 97.20 & 0.2557 \\
3 & 97.40 & 99.40 & 97.40 & \textbf{96.00} & \textbf{97.55} & 0.2237 \\
4 & 97.40 & 99.20 & 98.40 & 93.40 & 97.10 & 0.3885 \\
5 & 98.80 & 98.80 & \textbf{99.20} & 93.20 & 97.50 & 0.2162 \\
6 & 98.80 & \textbf{99.80} & 98.20 & 91.60 & 97.10 & 0.6701 \\
\bottomrule
\end{tabular*}
\end{table}

\subsubsection{Number of Flow-Matching Euler Steps}
% We ablate the number of Euler integration steps $K$ at inference time on the five-task RoboCasa365 subset. This experiment examines how the discretization of the learned velocity field affects action generation. We evaluate $K=5,6,\ldots,15$ while keeping the trained model and the remaining inference settings fixed. The multimodal condition is computed once per action chunk and reused across all $K$ velocity evaluations. Table~\ref{tab:supp_integration_steps} reports success rates for each task and their average. This comparison evaluates the sensitivity of task performance to the integration budget; fewer integration steps require fewer velocity-predictor evaluations per action chunk.
% Although $K=8$ achieves a slightly higher success rate, we retain the default setting of $K=10$, consistent with the inference setting used in $\pi_0$ and the default sampling configuration of the official $\pi_{0.5}$ implementation.
We ablate the number of Euler steps $K$ at inference time on the five-task RoboCasa365 subset to examine how the discretization of the learned velocity field affects action generation. We evaluate $K=5,10,15$ while keeping the trained model and the remaining inference settings fixed. The multimodal condition is computed once per action chunk and reused across all $K$ velocity evaluations. Tab.~\ref{tab:supp_integration_steps} reports per-task and average success rates. This comparison evaluates the sensitivity of task performance to the integration budget, with fewer Euler steps requiring fewer velocity-predictor evaluations per action chunk.

Among these settings, $K=10$ achieves the highest average success rate of 75.2\%, compared with 73.6\% for both $K=5$ and $K=15$. 
Compared with $K=10$, $K=5$ halves the number of velocity evaluations but reduces average success by 1.6\%, whereas $K=15$ increases the number of evaluations by 50\% without improving performance.

We retain the default setting of $K=10$, consistent with the inference setting used in $\pi_0$ and the default sampling configuration of the official $\pi_{0.5}$ implementation.

% \subsubsection{Spiking simulation steps on the RoboCasa365 subset}
% We further ablate the number of spiking simulation steps on the RoboCasa365 subset. We denote this number by $T_s$ to distinguish it from the flow-matching integration budget $K$: $T_s$ controls the number of internal spiking updates within a velocity evaluation, whereas $K$ controls the number of velocity evaluations used to generate an action chunk. The ablation covers $T_s=1,\ldots,6$ with $K=10$. Table~\ref{tab:supp_spiking_steps} reports per-task and average success rates.

\subsubsection{Number of Spiking Simulation Steps}
We also evaluate $T_s=1,\ldots,6$ on LIBERO with $K=10$. 
We train a separate model for each setting, changing only the number of spiking simulation steps and keeping all other settings fixed.
Tab.~\ref{tab:supp_libero_spiking_steps} reports all four suites. The average success rate ranges from 97.10\% to 97.55\%, showing limited variation and low sensitivity to the number of spiking simulation steps. 

For each configuration, we estimate residual-block arithmetic energy using its average firing rates measured on the test set. From the perspective of the performance–energy trade-off, the single-step configuration already achieves an average success rate of 97.20\% with the lowest residual-block energy of 0.1159\,mJ per action chunk. Increasing the number of spiking simulation steps to three improves average success to 97.55\%, but raises energy to 0.2237\,mJ, approximately $1.93\times$ that of the single-step configuration. Further increasing the number of steps does not consistently improve performance. For example, the six-step configuration achieves an average success rate of 97.10\%, while consuming $5.78\times$ the energy of the single-step configuration.

These results indicate that a single spiking update already supports effective action generation in the predictor with gated suppressive residual connections, while additional updates provide limited performance gains. This observation is consistent with our design objective of selectively suppressing spikes while preserving useful information and supports the use of a simple single-step configuration to balance task performance and theoretical arithmetic energy.

\begin{figure}[t]
    \centering
    \includegraphics[width=\linewidth]
    {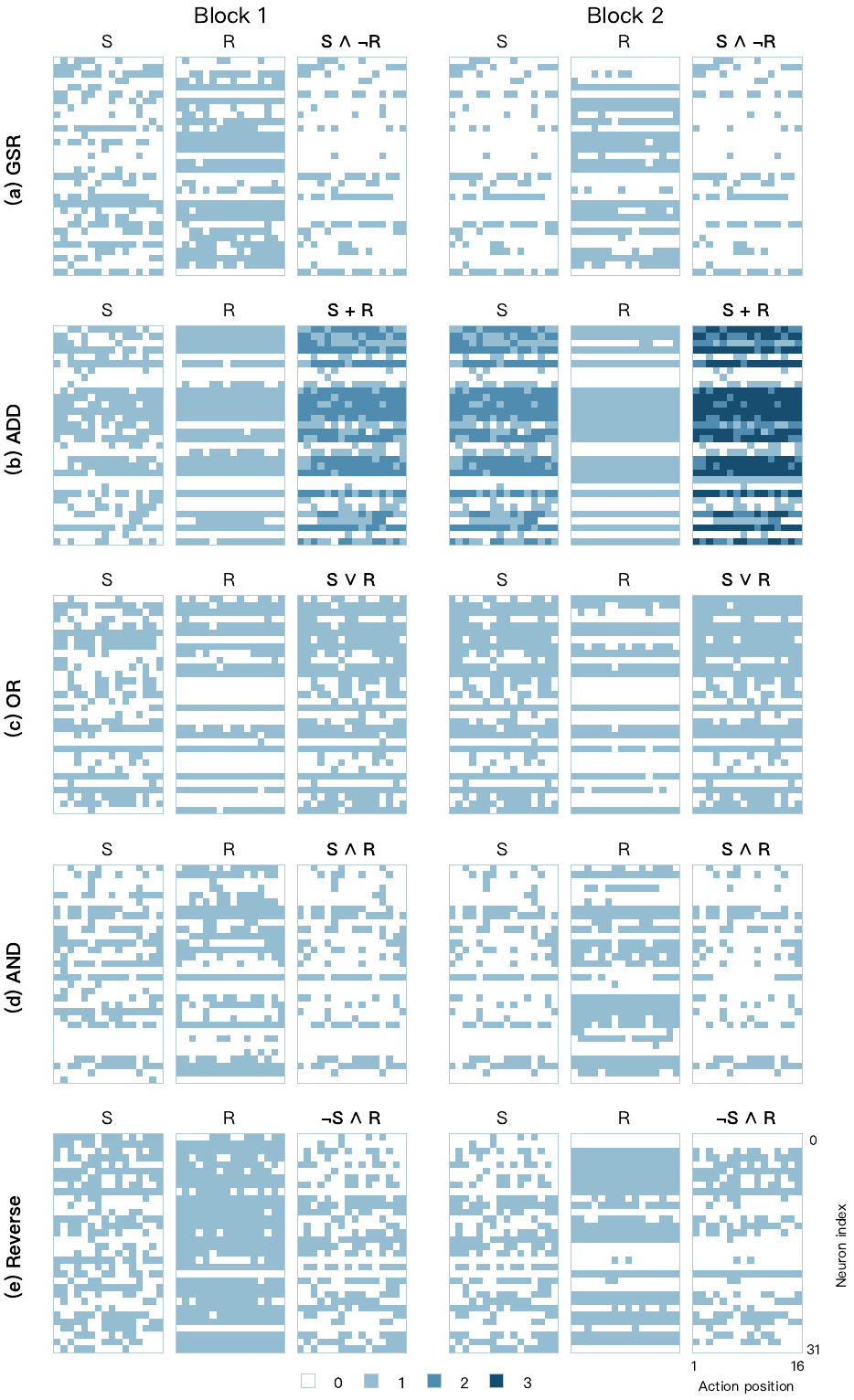}
    \caption{
    \textbf{Spike representations under different residual fusion strategies.}
    Each row shows an independently trained model using GSR, ADD, OR,
    AND, or reverse gating.
    For each block, we visualize the shortcut input $S$, residual-branch
    spikes $R$, and the fused output.
    Rows within each activation map correspond to 32 neurons, and columns
    correspond to 16 action positions.
    All models receive the same RoboCasa observation, instruction, and
    raw proprioceptive state, with the same noise seed.
    White denotes zero activation, while progressively darker blue
    indicates values of 1, 2, and 3.
    }
    \label{fig:residual_fusion_spikes}
\end{figure}

\begin{figure*}[t]
    \centering
    \includegraphics[width=\textwidth]{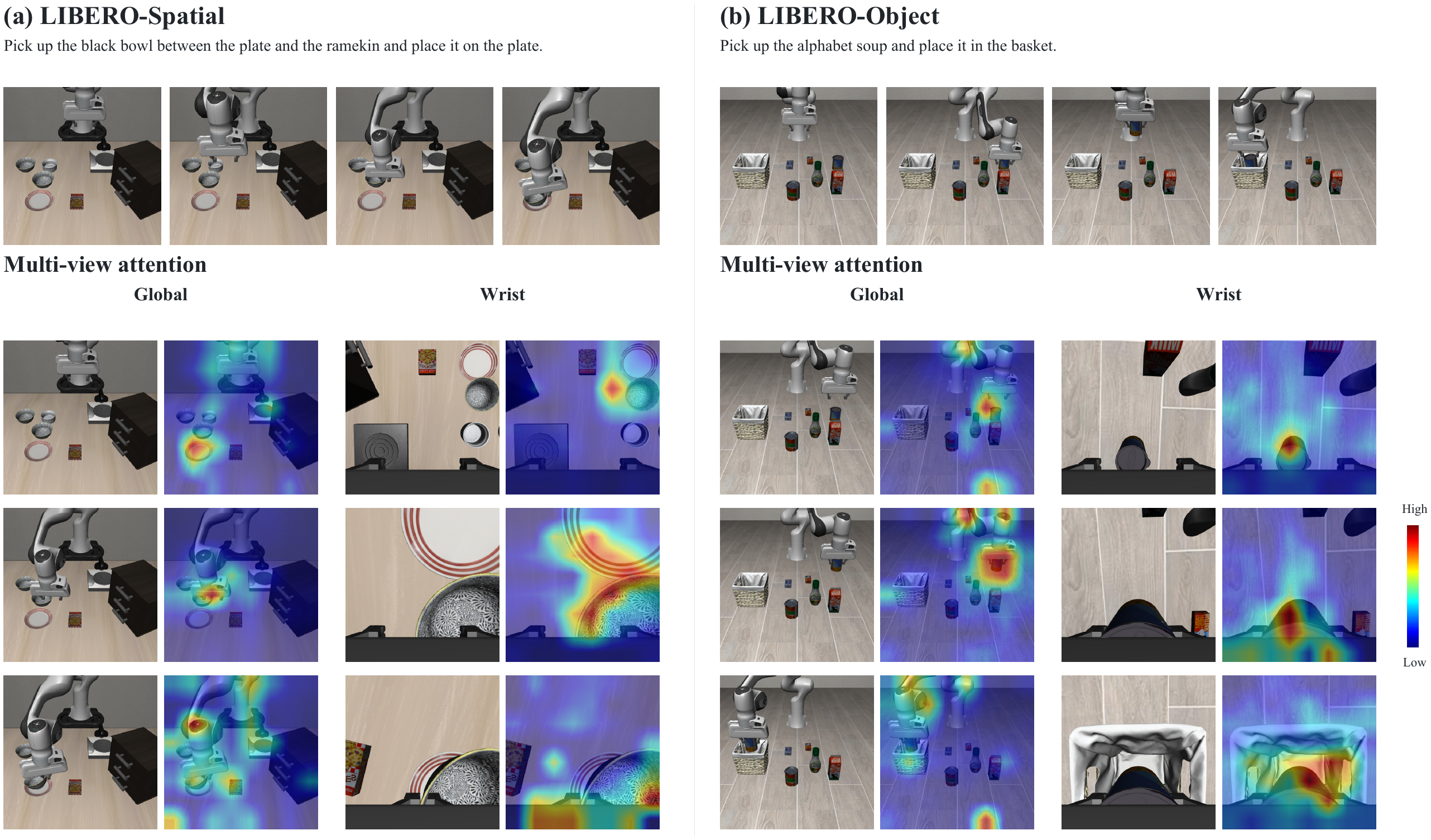}
    \caption{
    \textbf{Additional qualitative results on LIBERO-Spatial and LIBERO-Object.}
    (a) Pick up the black bowl between the plate and the ramekin and place it on the plate.
    (b) Pick up the alphabet soup and place it in the basket.
We show keyframes of task execution alongside global-view and wrist-view RGB observations and their corresponding attention maps. Warm and cool colors indicate higher and lower attention responses, respectively.
    }
    \label{fig:libero_spatial_object}
\end{figure*}

\subsection{Qualitative Comparison of Residual Fusion}
Fig.~\ref{fig:residual_fusion_spikes} visualizes how different fusion strategies transform spike representations across two consecutive blocks.
GSR computes $S \land \neg R$, retaining shortcut events only where the residual branch is inactive.
Its output therefore remains binary with values in $\{0,1\}$, preserving only shortcut spikes that are not suppressed by the residual branch.
In contrast, ADD retains active positions from both branches and sums their amplitudes where they overlap. The possible output values are $\{0,1,2\}$ after the first block and $\{0,1,2,3\}$ after the second block.
OR preserves the union of active positions and therefore increases spike activity when the residual branch introduces spikes at inactive shortcut positions, while keeping the output values within $\{0,1\}$.
Thus, binary-valued fusion alone does not imply sparse activity.

AND computes $S \land R$ and retains only co-active positions, whereas
GSR retains shortcut events at positions where $R=0$.
Both operations can reduce shortcut activity, but impose complementary
conditions on which events survive.
Reverse gating computes $\neg S \land R$: it retains residual events
only where the shortcut is inactive.
Consequently, its output is disjoint from the active shortcut positions
and may introduce events at previously inactive locations.
This differs from GSR, which selectively removes events while preserving
a subset of the shortcut representation.

Overall, the distinct properties of these fusion strategies lead to different spike representations in terms of activation magnitude, sparsity, and spatial distribution. ADD accumulates activation magnitudes, while OR expands the set of active positions while preserving binary outputs. AND and GSR selectively retain shortcut events under complementary conditions, whereas reverse gating retains residual events outside the active shortcut positions. These differences highlight that binary outputs alone do not ensure sparse activity; the fusion rule also determines which events propagate across blocks. In particular, GSR preserves a subset of the shortcut representation through selective suppression, providing a structural basis for sparse binary information transmission.

\begin{figure*}[t]
    \centering
    \includegraphics[width=\textwidth]{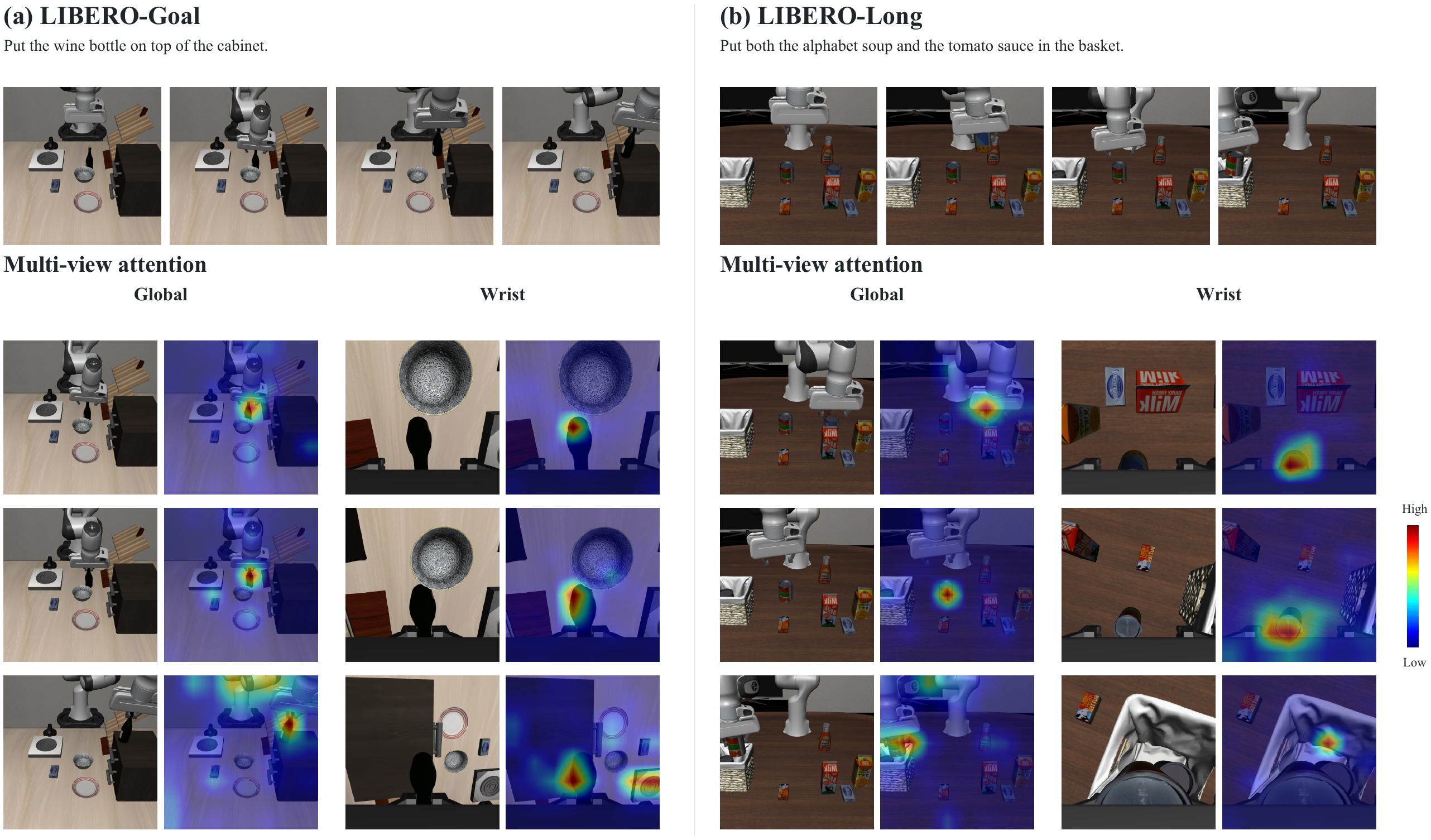}
    \caption{
    \textbf{Additional qualitative results on LIBERO-Goal and LIBERO-Long.}
    (a) Put the wine bottle on top of the cabinet.
    (b) Put both the alphabet soup and the tomato sauce in the basket.
We show keyframes of task execution alongside global-view and wrist-view RGB observations and their corresponding attention maps. Warm and cool colors indicate higher and lower attention responses, respectively.
    }
    \label{fig:libero_goal_long}
\end{figure*}

\begin{figure*}[t]
    \centering
    \includegraphics[width=\textwidth]{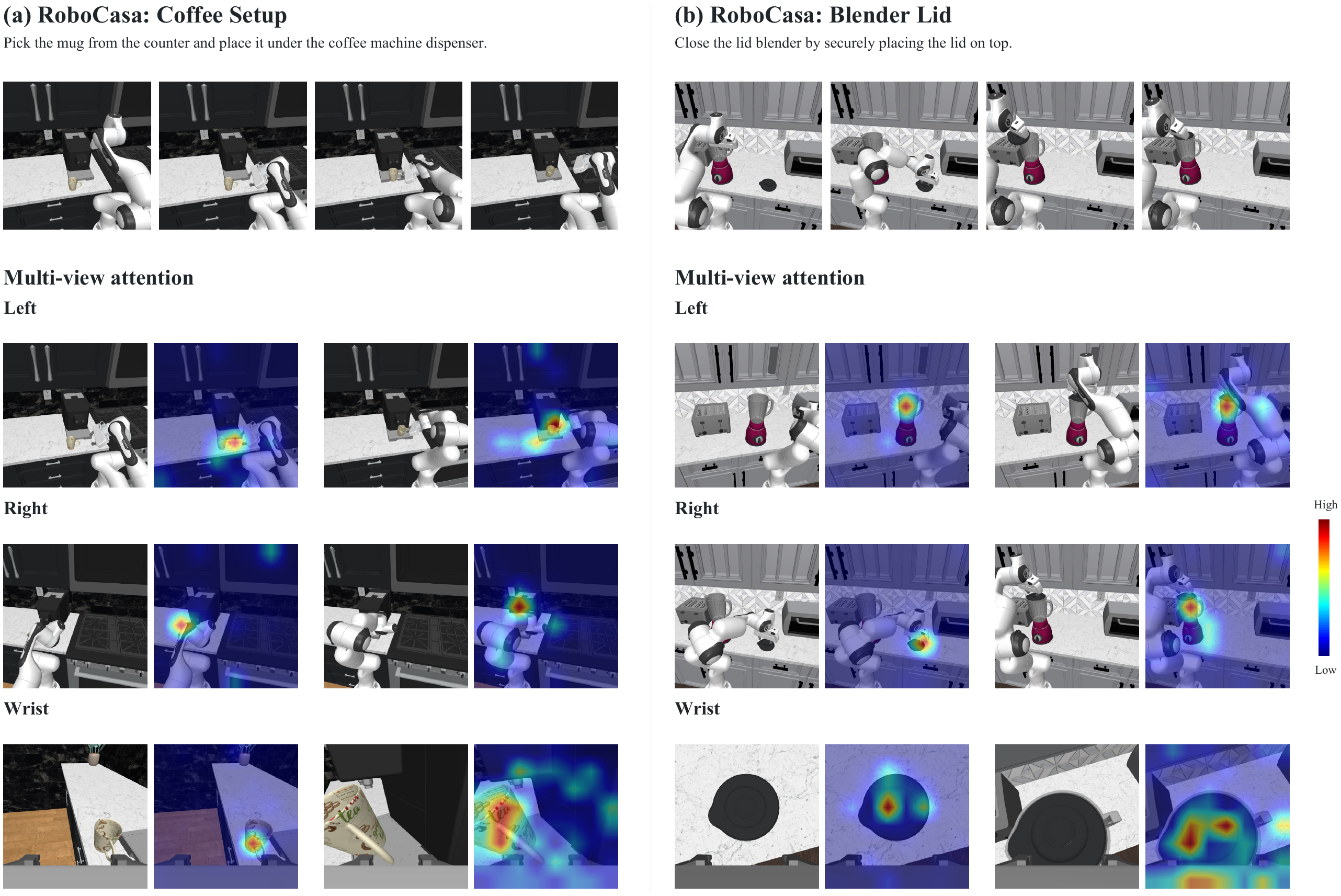}
    \caption{
    \textbf{Additional qualitative results on object manipulation tasks in the RoboCasa365 subset.}
    (a) Coffee Setup: pick up the mug from the counter and place it under the coffee machine dispenser.
    (b) Blender Lid: pick up the lid and place it on top of the blender.
We show keyframes of task execution alongside left-view, right-view, and wrist-view RGB observations and their corresponding attention maps. Warm and cool colors indicate higher and lower attention responses, respectively.
    }
    \label{fig:robocasa_object_manipulation}
\end{figure*}

\section{More Visualization}
\label{sec:more_visualization}
This section presents additional qualitative results on LIBERO, the five-task RoboCasa365 subset, and real-world manipulation tasks. We visualize task execution alongside multi-view RGB observations and the corresponding cross-attention maps to examine how SpikeFlowVLA attends to task-relevant visual information during manipulation. On LIBERO, we focus on how attention follows task-relevant objects, spatial relationships, and changing manipulation targets across the four suites. On the RoboCasa365 subset, we examine task-dependent differences between localized responses during object and appliance interaction and broader scene-level responses during navigation. 
% In real-world experiments, we focus on how head and wrist views provide complementary information for placement alignment, tool interaction, and bimanual coordination. 
In real-world experiments, we examine the method's task performance in complex physical environments, focusing on its ability to attend to task-relevant objects and interaction regions despite background clutter during placement alignment, tool interaction, and bimanual coordination.
Together, these visualizations illustrate how attention varies with task requirements, camera viewpoints, and manipulation stages.

\subsection{LIBERO}
Figs.~\ref{fig:libero_spatial_object} and~\ref{fig:libero_goal_long} present representative tasks from all four LIBERO suites: Spatial, Object, Goal, and Long. Each panel shows some frames of task execution above global-view and wrist-view observations with their corresponding attention maps. We observe strong responses around target objects, gripper--object interaction regions, and placement destinations, with attention patterns varying across manipulation stages. We analyze specific examples below.

\mypara{Spatial.}
Fig.~\ref{fig:libero_spatial_object}(a) illustrates the LIBERO-Spatial task of picking up the black bowl between the plate and the ramekin and placing it on the plate. This task requires identifying the intended object through its spatial relationship with nearby objects. The global-view attention highlights regions around the target bowl and the plate, with strong responses near the bowl--gripper interaction region during grasping. The wrist-view attention additionally covers local regions around the bowl and plate boundaries. These patterns are consistent with the spatial localization and placement alignment required by the task, illustrating complementary information from global and close-range observations.

\mypara{Object.}
Fig.~\ref{fig:libero_spatial_object}(b) shows the LIBERO-Object task of placing the alphabet soup in the basket. Among multiple food packages and containers, the global-view attention exhibits strong responses around the target can and gripper during grasping and lifting, while the wrist-view attention highlights the target at close range. During placement, attention also covers the basket interior and the interaction region between the held object and the basket. This example illustrates how visual attention follows the manipulation process from the object to its destination.

\mypara{Goal.}
Fig.~\ref{fig:libero_goal_long}(a) presents the LIBERO-Goal task of placing the wine bottle on top of the cabinet. During approach and grasping, both views exhibit concentrated responses near the bottle, with the wrist view highlighting the bottle and its local grasping region. As the bottle moves above the cabinet, strong global-view responses appear around the bottle and cabinet top, while wrist-view attention remains focused on the nearby bottle. These changes reflect shifts in attention during the transition from grasping the object to placing it at the specified destination.

\mypara{Long.}
Fig.~\ref{fig:libero_goal_long}(b) illustrates the LIBERO-Long task of placing both the alphabet soup and the tomato sauce in the basket. This task requires sequential manipulation of different objects through repeated grasping, transport, and placement. Across the illustrated stages, strong global-view responses appear near the currently manipulated object and subsequently near the basket. The wrist-view maps highlight the object in front of the gripper and the basket interior as it enters the close-range view. These observations suggest that visual attention shifts across task stages and follows changing manipulation targets even in long-horizon tasks.

Overall, these visualizations qualitatively demonstrate that our method attends to the corresponding targets during task execution across the four suites, with global and wrist views providing complementary scene-level and local interaction cues.

\subsection{RoboCasa365 Subset}

\begin{figure*}[t]
    \centering
    \includegraphics[width=\textwidth]{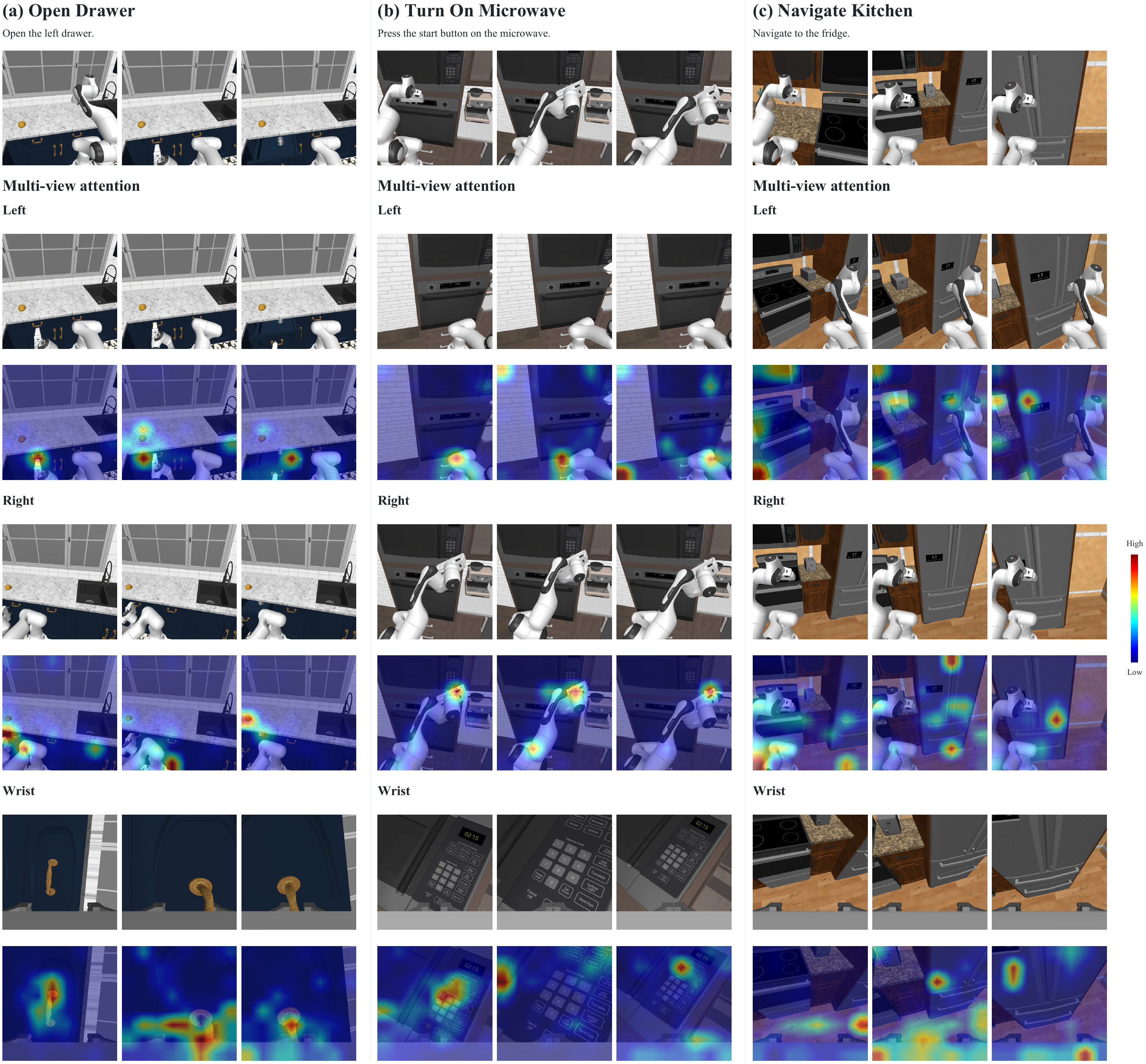}
    \caption{
    \textbf{Additional qualitative results on interaction and navigation tasks in the RoboCasa365 subset.}
    (a) Open Drawer: open the left drawer.
    (b) Turn On Microwave: press the start button on the microwave.
    (c) Navigate Kitchen: navigate to the refrigerator.
We show keyframes of task execution alongside left-view, right-view, and wrist-view RGB observations and their corresponding attention maps. Warm and cool colors indicate higher and lower attention responses, respectively.
    }
    \label{fig:robocasa_interaction_navigation}
\end{figure*}

We select five tasks from RoboCasa365 to cover different manipulation requirements, including lid closing, mug placement, navigation, drawer opening, and button interaction. These tasks involve object handling, spatial alignment, scene understanding, and interactions with articulated objects and appliance controls. The visualizations examine how attention varies across these task types and shifts between manipulated objects, interaction regions, and target locations during execution.
Figs.~\ref{fig:robocasa_object_manipulation} and~\ref{fig:robocasa_interaction_navigation} present additional qualitative results on all five tasks in our RoboCasa365 subset. Each panel shows task execution keyframes together with RGB observations and attention maps from the left, right, and wrist cameras.

\mypara{Coffee Setup.}
Fig.~\ref{fig:robocasa_object_manipulation}(a) illustrates the Coffee Setup task, in which the robot picks up a mug and places it under the coffee dispenser. Both the left and right views show strong attention responses around the mug and the gripper. The wrist-view attention maps consistently highlight the mug's location, indicating that the model attends to the manipulated object during task execution.

\mypara{Blender Lid.}
Fig.~\ref{fig:robocasa_object_manipulation}(b) shows the Blender Lid task. The attention maps reveal complementary responses across viewpoints: the left view highlights the blender container, whereas the right view captures the lid near the gripper during pickup and the upper part of the blender during placement. The wrist view provides a close-range observation of the lid, with strong responses over its surface and nearby interaction regions. Together, these observations illustrate attention to both the manipulated lid and its intended placement location.

\mypara{Open Drawer.}
Fig.~\ref{fig:robocasa_interaction_navigation}(a) presents the Open Drawer task. In the left view, strong responses appear near the target drawer handle and the approaching gripper. The wrist-view maps initially highlight the handle and subsequently emphasize the local handle--gripper interaction region as the drawer is pulled open. The right-view responses are more distributed and also cover parts of the robot and surrounding counter. This example illustrates how close-range observations can expose task-relevant interaction details.

\begin{figure*}[t]
    \centering
    \includegraphics[width=\textwidth]{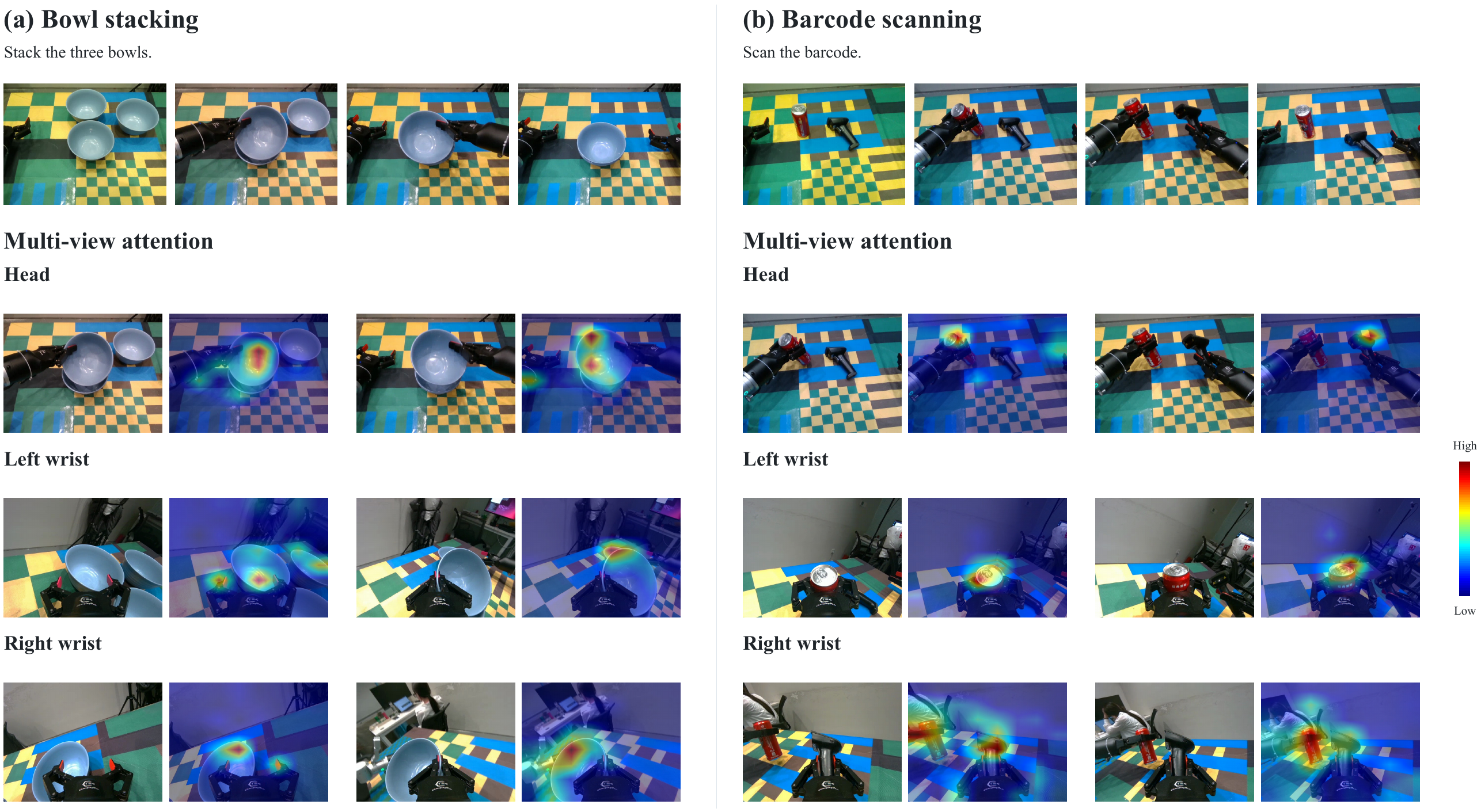}
    \caption{
    \textbf{Additional qualitative results on real-world bowl stacking and barcode scanning.}
    (a) Stack the three bowls.
    (b) Scan the barcode on a can using a handheld scanner.
We show keyframes of task execution alongside head-view, left-wrist-view, and right-wrist-view RGB observations and their corresponding attention maps. Warm and cool colors indicate higher and lower attention responses, respectively.
    }
    \label{fig:realworld_stacking_scanning}
\end{figure*}

\begin{figure*}[t]
    \centering
    \includegraphics[width=\textwidth]{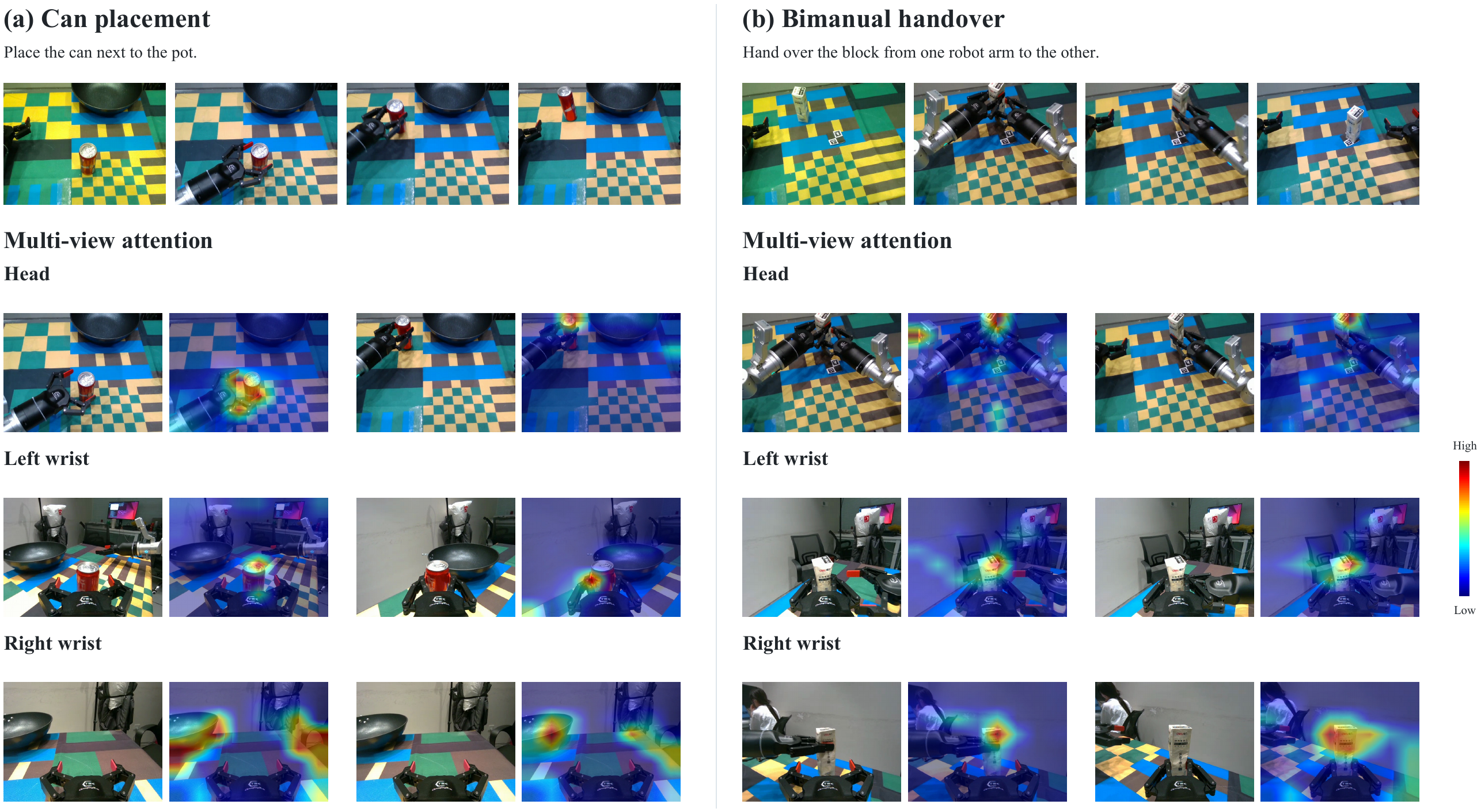}
    \caption{
    \textbf{Additional qualitative results on real-world can placement and bimanual handover.}
    (a) Place the can next to the pot.
    (b) Transfer the block from one robot arm to the other and subsequently place it on the table.
We show keyframes of task execution alongside head-view, left-wrist-view, and right-wrist-view RGB observations and their corresponding attention maps. Warm and cool colors indicate higher and lower attention responses, respectively.
    }
    \label{fig:realworld_placement_handover}
\end{figure*}

\mypara{Turn On Microwave.}
Fig.~\ref{fig:robocasa_interaction_navigation}(b) shows the Turn On Microwave task, where the robot presses the microwave's start button. The right-view attention consistently highlights the end-effector region near the microwave control panel, while the wrist-view maps exhibit responses over different parts of the panel across the illustrated stages.
The left-view attention responses cover the robot and nearby appliances, indicating a focus on regions relevant to interactions with the appliances.

\mypara{Navigate Kitchen.}
Fig.~\ref{fig:robocasa_interaction_navigation}(c) illustrates the Navigate Kitchen task, in which the robot approaches the refrigerator. Unlike the localized interaction patterns observed in grasping tasks, attention during navigation is distributed across the refrigerator, neighboring appliances, counter boundaries, and floor regions. As the viewpoint changes and the robot approaches its destination, prominent responses appear on different parts of the refrigerator in the external and wrist views. These patterns are consistent with the use of broader scene context during navigation.

% Across the five tasks, the visualizations show task- and view-dependent attention patterns. Object manipulation tends to elicit localized responses around the manipulated object and the end effector, while navigation produces more distributed responses across the surrounding scene to capture contextual information. The three camera views provide complementary observations of these regions.
Across the five tasks, attention patterns vary with the visual information required for execution. Object and appliance interaction elicit localized responses around manipulated objects, contact regions, and target locations, whereas navigation produces more distributed responses across the surrounding scene. This contrast highlights the different visual requirements of local manipulation and scene-level navigation.

\subsection{Real-World Experiments}
We select four real-world tasks to examine complementary manipulation capabilities: bowl stacking requires grasping and placement alignment, can placement involves positioning an object relative to a target location, barcode scanning requires coordination between an object and a tool, and handover followed by placement involves bimanual coordination and sequential manipulation. Together, these tasks extend the simulation evaluation to physical interactions under real-world sensing and execution conditions.

Figs.~\ref{fig:realworld_stacking_scanning} and~\ref{fig:realworld_placement_handover} present additional qualitative results on four real-world humanoid manipulation tasks: bowl stacking, barcode scanning, can placement, and bimanual handover. Each panel shows task execution keyframes together with RGB observations and attention maps from the head, left wrist, and right wrist cameras. These examples illustrate visual attention during object manipulation and coordinated two-arm interactions in a real workspace with a patterned tabletop and background clutter.

\mypara{Bowl stacking.}
Fig.~\ref{fig:realworld_stacking_scanning}(a) shows the task of stacking three bowls. Across the illustrated stages, the head-view maps exhibit strong responses over the manipulated bowl and its interaction region with the gripper. The wrist-view maps additionally highlight local regions of the bowl interiors and rims, with attention locations changing as the bowls are moved into position. These observations are consistent with the visual information required for grasping and aligning the bowls during stacking. The head view provides broader spatial context, while the wrist views expose close-range details of the manipulated objects.

\mypara{Barcode scanning.}
Fig.~\ref{fig:realworld_stacking_scanning}(b) illustrates a coordinated task in which one hand holds a can while the other manipulates a handheld barcode scanner. The head-view attention highlights the held can in one stage and the scanner region in another. The left wrist exhibits concentrated responses near the upper portion of the can, while the right wrist captures responses around both the scanner and the can. These patterns are consistent with attention to the two objects involved in the scanning interaction.

\mypara{Can placement relative to a reference object.}
Fig.~\ref{fig:realworld_placement_handover}(a) presents the task of placing a can next to a pot. In the head view, strong attention responses follow the can and nearby gripper as the object moves toward the pot. The left wrist similarly highlights the can at close range across the illustrated stages. In contrast, the right wrist exhibits broader responses around the pot and surrounding workspace. This example illustrates complementary observations of the manipulated object and the reference object that defines its intended placement location.

\mypara{Bimanual object handover.}
Fig.~\ref{fig:realworld_placement_handover}(b) shows the transfer of a block from one robot arm to the other, followed by placement on the table. During the illustrated handover stages, the head-view maps highlight the block and the region where the two grippers meet. Both wrist views also exhibit strong responses near the block and adjacent gripper--object interaction regions, despite observing the exchange from different perspectives. The attention patterns remain associated with the transferred object as the receiving hand takes over, providing qualitative evidence of task-relevant visual focus during bimanual interaction.

Overall, these real-world examples show that the method attends to task-relevant objects and interaction regions in complex physical environments with background clutter. Together with the task success rates, these observations support its effectiveness in object placement, tool interaction, and bimanual manipulation under real-world sensing and execution conditions. Compared with simulation, these tasks involve variations in object appearance, contact dynamics, and execution accuracy, providing further evidence of the method's ability to perform manipulation beyond simulated environments.

\section{Related Work}

\subsection{VLA Models and Generative Action Prediction}

By action-generation mechanism, existing VLA models can be grouped into autoregression, direct continuous regression, diffusion, and flow matching. Autoregressive methods such as OpenVLA~\cite{kim2024openvla} encode actions as discrete tokens, but sequential decoding and quantization error limit efficiency and precision. Direct continuous regression methods such as OpenVLA-OFT~\cite{kim2025oft} predict action chunks in parallel with simple inference, but deterministic outputs do not explicitly represent multimodal action distributions. Diffusion methods such as Diffusion Policy~\cite{chi2025diffusion} model multimodal continuous actions through iterative denoising, at the cost of repeated network evaluations. Flow-matching methods learn conditional velocity fields and generate continuous actions through numerical integration~\cite{lipman2023flow}, with representative models including $\pi_0$, $\pi_{0.5}$, and GR00T N1~\cite{black2024pi_0,black2025pi,bjorck2025gr00t}. Continuous distribution modeling supports generative control, but repeated velocity evaluations remain costly, motivating lightweight spiking action heads.

\subsection{Spiking Neural Networks and Spiking VLAs}
SNNs convey information through sparse events, offering potential for low-energy computation~\cite{roy2019towards}. Advances in surrogate-gradient learning~\cite{neftci2019surrogate} and deep spiking networks~\cite{hu2021spiking,fang2021deep} have improved their trainability and representational capacity, supporting robotic action generation.

% NeuroVLA~\cite{guo2026brain} introduces spiking action decoding into a brain-inspired VLA framework, generating continuous actions with a spiking residual head. Spike-driven VLA~\cite{wang2026spike} uses a spiking action-chunk Transformer for parallel action prediction, while DS-VLA~\cite{lyu2026dsvla} combines dendritic spiking dynamics with inhibitory gating. Beyond direct action prediction, spiking computation also supports iterative generation. Spiking Diffusion Policy~\cite{hou2024sdp} uses a spiking U-Net to predict diffusion noise, while PoT-LIF~\cite{liu2026potlif} builds on pretrained $\pi_{0.5}$ and uses graded-amplitude spikes for event-driven computation in selected linear projections of its vision-language backbone and flow-matching action expert. 
NeuroVLA~\cite{guo2026brain} introduces spiking action decoding into a
brain-inspired VLA framework, generating continuous actions with a spiking
residual head. Spike-driven VLA~\cite{wang2026spike} uses a spiking
action-chunk Transformer for parallel action prediction, while
DS-VLA~\cite{lyu2026dsvla} combines dendritic spiking dynamics with inhibitory gating. Beyond direct action prediction, spiking computation also supports iterative generation. Spiking Diffusion Policy~\cite{hou2024sdp} uses a spiking U-Net to predict diffusion noise, while PoT-LIF~\cite{liu2026potlif} builds on pretrained $\pi_{0.5}$ and uses graded-amplitude spikes for event-driven computation in selected linear projections of its vision-language backbone and flow-matching action expert.
To avoid the multi-valued spikes caused by graded amplitudes or additive
residuals in prior spiking designs, we present a lightweight binary-spiking
flow-matching action head, built on a shallow stack of two GSR blocks to
preserve sparse $\{0,1\}$ inter-block transmission via selective suppression.
% We focus on lightweight flow-matching action heads and binary transmission, using a shallow architecture to reduce repeated velocity-evaluation costs and selective response suppression to maintain sparse binary representations for continuous action generation.

\section{Limitations}
\label{sec:limitations}
To reduce the arithmetic cost of flow-matching action generation while maintaining task performance, we propose SpikeFlowVLA, which combines a lightweight binary velocity predictor with gated suppressive residual connections.
Nevertheless, our method has two limitations.
First, similar to NeuroVLA~\cite{guo2026brain}, our spiking network
training still relies on GPU acceleration and surrogate gradients.
Adapting the training procedure to dedicated neuromorphic platforms,
such as Loihi~\cite{davies2018loihi} and
Tianjic~\cite{pei2019towards}, remains an important direction for
exploring the energy-efficiency potential of spiking computation
during training.
Second, to provide a consistent basis for comparison across methods,
our energy evaluation uses theoretical arithmetic costs under a
shared operation-cost model~\cite{horowitz2014computing}, rather than direct hardware measurements.
Future work will deploy our design on hardware that supports
event-driven computation to validate its practical energy savings.

\end{document}